\documentclass[11pt,letterpaper]{article}
\usepackage[hmargin=1in,top=.87in,bottom=.93in]{geometry}
\usepackage[T1]{fontenc}
\usepackage[utf8]{inputenc}
\usepackage{lmodern}
\usepackage{amsmath,amssymb,amsthm}
\usepackage{microtype}
\usepackage[skip=3pt plus 1pt,indent=0pt]{parskip}
\usepackage{enumitem,setspace}
\usepackage[linesnumbered,ruled,noline]{algorithm2e}
\usepackage{graphicx,booktabs,float,subcaption,placeins}
\usepackage[authoryear,round]{natbib}
\usepackage[dvipsnames]{xcolor}
\usepackage{xurl}
\usepackage[unicode,colorlinks=true,linkcolor=black,citecolor=MidnightBlue,urlcolor=MidnightBlue]{hyperref}
\usepackage{bookmark}
\hypersetup{
  pdftitle={Robust Federated Newton Methods via Convex Hull Search},
  pdfauthor={Yikai Xu, Zhao Chen, Christina Dan Wang}}
\setlist{nosep}
\allowdisplaybreaks[1]
\newcommand{\bfm}[1]{\ensuremath{\mathbf{#1}}}
\newcommand{\bfsym}[1]{\ensuremath{\boldsymbol{#1}}}
\newcommand{\bb}{\bfm{b}}
\newcommand{\be}{\bfm{e}}
\newcommand{\bg}{\bfm{g}}
\newcommand{\bm}{\bfm{m}}
\newcommand{\br}{\bfm{r}}
\newcommand{\bu}{\bfm{u}}
\newcommand{\bw}{\bfm{w}}
\newcommand{\bx}{\bfm{x}}
\newcommand{\by}{\bfm{y}}
\newcommand{\bA}{\bfm{A}}
\newcommand{\bB}{\bfm{B}}
\newcommand{\bG}{\bfm{G}}
\newcommand{\bH}{\bfm{H}}
\newcommand{\bI}{\bfm{I}}
\newcommand{\bN}{\bfm{N}}
\newcommand{\bR}{\bfm{R}}
\newcommand{\bS}{\bfm{S}}
\newcommand{\bU}{\bfm{U}}
\newcommand{\bX}{\bfm{X}}
\newcommand{\cB}{{\cal B}}
\newcommand{\cD}{{\cal D}}
\newcommand{\cE}{{\cal E}}
\newcommand{\cH}{{\cal H}}
\newcommand{\cL}{{\cal L}}
\newcommand{\cN}{{\cal N}}
\newcommand{\cQ}{{\cal Q}}
\newcommand{\cS}{{\cal S}}
\newcommand{\bbeta}{\bfsym{\beta}}
\newcommand{\bmu}{\bfsym{\mu}}
\newcommand{\bpsi}{\bfsym{\psi}}
\newcommand{\btheta}{\bfsym{\theta}}
\newcommand{\bxi}{\bfsym{\xi}}
\newcommand{\bSigma}{\bfsym{\Sigma}}
\newcommand{\RR}{\mathbb{R}}
\newcommand{\PP}{\mathbb{P}}
\newcommand{\EE}{\mathbb{E}}
\DeclareMathOperator*{\argmin}{argmin}
\DeclareMathOperator{\cov}{cov}
\newtheorem{con}{Condition}
\newtheorem{thm}{Theorem}

\title{\bfseries Robust Federated Newton Methods\\via Convex Hull Search}
\author{Yikai Xu\thanks{Department of Data Science and Artificial Intelligence, The Hong Kong Polytechnic University, Hong Kong, China. Email:
\href{mailto:yikai.xu@polyu.edu.hk}{\nolinkurl{yikai.xu@polyu.edu.hk}}}, Zhao Chen\thanks{School of Data Science, Fudan University, Shanghai, China. Email:
\href{mailto:zchen_fdu@fudan.edu.cn}{\nolinkurl{zchen_fdu@fudan.edu.cn}}}, and Christina Dan Wang\thanks{Business Division, NYU Shanghai, Shanghai, China. Email:
\href{mailto:christina.wang@nyu.edu}{\nolinkurl{christina.wang@nyu.edu}}}}
\date{}
\begin{document}
\maketitle

\begin{abstract}
In modern massive data analysis, federated learning plays a critical role in enhancing scalability, efficiency and privacy protection.
Heterogeneity and robustness are key aspects related to the accuracy and reliability of a federated learning algorithm.
In this work, we first introduce the convex hull search method.
The core technical insight in convex hull search is that we can reformulate the distributed Newton (or least-squares) problem with a convex hull constraint as a weight optimization problem.
Then, guided by convex hull search, we propose two federated learning algorithms: CHS (Convex Hull Search) and MCHS (Median Convex Hull Search).
The proposed algorithms have two main advantages: fast convergence and robustness to abnormal devices in a federated system.
On the theoretical side, the corresponding convergence rate and asymptotic normality for inference are established.
Extensive numerical experiments have shown the superiority and broad applicability of our methods in settings including logistic regression (smooth and convex) and least absolute deviation regression (non-smooth and convex) on synthetic data and Gaussian process regression (smooth and non-convex)
on real building energy load data.
\end{abstract}

\noindent\textit{Keywords:} federated learning; distributed statistics; Byzantine robust; data heterogeneity; Newton method; gradient descent

\section{Introduction}
\subsection{Background}
With the development of information technology, data collection is becoming increasingly convenient.
Many entities have devices that can independently collect, store, and analyze data.
For example, different hospitals may collect data from patients and establish their own data management system; mobile phones will record your browsing history to make a personalized recommendation for you.
Data collected by these independent entities are scattered around different space positions and have their own peculiar characteristics.
Implementing data analysis procedures in a traditional centralized manner on this type of scattered data naturally faces some challenges.
The first and foremost concern is that due to privacy and security considerations, data may not be allowed to be shared directly.
This makes it impossible to bring data that are stored on different devices into a single machine.
The second is communication efficiency.
Even if data are sharable under some encryption strategy, transmission among these entities that are usually located in different physical locations is time consuming and unreliable.
The third is data size.
The total data size of all these entities may be extremely large and thus have high requirements on storage and computing performance.
All these difficulties make federated learning a natural technical solution.

For a federated system, there are $K$ independent entities called workers that each own a part of the data: $\bx_{ki}\in\RR^p\sim \cD_k$, $i\in[n], k\in[K]$, where $[n]=\{1,\cdots,n\}, [K]=\{1,\cdots,K\}$ and equal data sizes are assumed.
There is also a master in each federated system that is responsible for information exchange.
Each worker can download from or upload to the master. This interaction process is named communication.
Direct information exchange among workers is prohibited.
The data distributions of different workers, $\cD_k$, $k\in[K]$, may differ due to the local
characteristics, and this is called data heterogeneity or non-i.i.d. data.
Given a loss function $\ell:\RR^p\times\RR^d\rightarrow\RR$ parameterized by a $d$-dimensional parameter $\btheta$, the target of federated learning is to solve the empirical risk minimization problem
\begin{align}\label{empirical_risk_minimization}
\min_{\btheta\in\RR^d}\frac{1}{nK}\sum_{k=1}^K\sum_{i=1}^n\ell(\bx_{ki}, \btheta),
\end{align}
with only intermediary messages, not the data observations themselves, allowed
to be exchanged through the master.
A fundamental and illustrative example is the one-shot average \citep{zhang2013communication,mcmahan2017communication}, in which each worker
first computes a local minimizer $\widehat{\btheta}_k=\argmin_{\btheta\in\RR^d}n^{-1}\sum_{i=1}^n\ell(\bx_{ki},\btheta)$ and then transmits it to the master.
The master receives these local parameters and takes a one-shot average $\bar{\btheta}=K^{-1}\sum_{k=1}^K\widehat{\btheta}_k$ as an approximate solution of
(\ref{empirical_risk_minimization}).
When only data summary quantities, like $\widehat{\btheta}_k$, are transmitted, data privacy is protected and communication efficiency is enhanced.
Furthermore, the local data size $n$ is usually small, and thus the data can be easily processed by the workers themselves.
Such a procedure is called divide-and-conquer and is a standard work flow in federated learning.

However, there are usually two factors that obstruct federated learning in practical situations \citep{allouah2023fixing,zhu2023byzantine}.
One is system robustness.
During the learning process, the communication between worker and master is vulnerable due to reasons including channel noise,
device crashes and even malicious attacks.
As a consequence, the worker may upload arbitrary faulty messages to the master and cause the learning result to deteriorate. This is called Byzantine contamination \citep{lamport2019byzantine}.
To defend against such failures, federated learning algorithms are required to be Byzantine robust: when some workers are malfunctioning,
their effect should be limited to the learning process.
This motivated a line of work that uses robust aggregation including the median and the trimmed mean \citep{blanchard2017machine,yin2018byzantine,tu2021variance}.
The other is data heterogeneity.
If the data distributions of different workers are the same, i.e., $\cD_k=\cD$, this means $\bx_{ki}, k\in[K], i\in[n]$ are i.i.d. samples and the problem reduces to the classic distributed learning scenario \citep{zhang2013communication,huang2019distributed,jordan2019communication,fan2023communication,wu2023quasi}.
However, in practice, different workers in a federated system typically represent different agencies, institutions and individuals.
Data distributions on different workers usually have their own characteristics due to spatial and temporal factors and therefore make i.i.d. assumptions not realistic.
This is called data heterogeneity.
The concept of federated learning has been proposed as an extension of distributed learning to include more realistic settings such as data heterogeneity \citep{mcmahan2017communication,li2020federated,kairouz2021advances}.
To be Byzantine robust in a heterogeneous environment is much more difficult than in the homogeneous case.
In a homogeneous system, samples all come from the same population such that the data information lost in Byzantine workers is replaceable by other workers.
This is not true when heterogeneity exists.
Furthermore, identification of Byzantine workers is more difficult in a heterogeneous environment since we cannot tell whether the differences among workers are from regular heterogeneity or Byzantine contamination.

\subsection{Problem setting}
In this work, we aim to design a federated learning algorithm that can leverage data heterogeneity effectively and be Byzantine robust. Mathematically, assume there are fixed Byzantine workers with index set $\cB\subset [K]$ and proportion $\alpha\in[0,\frac{1}{2}), |\cB|=\alpha K$.
The honest set is $\cH$, such that $\cH\cap\cB=\emptyset$, $\cH\cup\cB=[K]$.
Denote any quantity that needs to be transmitted from the $k$th worker to the master during the algorithm by $\bx_k$,
and denote by $\widetilde{\bx}_k$ the quantity actually received by the master. Byzantine contamination is encoded as follows:
\begin{align*}
\widetilde{\bx}_k=\bx_k\mathbb{I}_{\{k\in\cH\}}+*\mathbb{I}_{\{k\in\cB\}},
\end{align*}
where $*$ is a quantity of the same dimension as $\bx_k$ but is filled with arbitrary values. Under Byzantine contamination, since the data in Byzantine workers are viewed as no longer
accessible, define the honest empirical minimizer:
\begin{align*}
\widehat{\btheta}_\cH = \argmin_{\btheta\in\RR^d}\frac{1}{n|\cH|}\sum_{k\in\cH}\sum_{i=1}^n\ell(\bx_{ki},\btheta),
\end{align*}
where, within each worker, we have i.i.d. samples $\bx_{ki} \stackrel{i.i.d.}{\sim} \cD_k,i\in[n]$, but each worker may have a different distribution $\cD_k, k\in[K]$.
When there is no contamination, i.e. $\cH=[K]$, $\widehat{\btheta}_\cH$ recovers the solution of (\ref{empirical_risk_minimization}).
The overall goal of this work is to design a federated learning algorithm targeting $\widehat{\btheta}_\cH$ that can converge fast and is insensitive to the effect of Byzantine workers.
We also try to maintain a reasonable communication cost due to the communication restriction.

\subsection{Related work}
We review recent work that specifically targets Byzantine robust federated learning.
A central question is the robust-accuracy tradeoff \citep{allouah2023fixing,zhu2023byzantine}.
Ideally, if one algorithm can tell which messages are from honest workers $\cH$, then just taking an average of them for aggregation will lead to exact convergence to $\widehat{\btheta}_\cH$.
However, with no concrete assumptions on heterogeneity and contamination mode, federated learning algorithms cannot perfectly tell whether the differences among workers are from data heterogeneity or abnormal behavior.
As a consequence, to exclude the bad effect from Byzantine workers, robust aggregation either takes less information than honest workers can provide or still
leaves some contamination in addition to all the honest information.
This robust-accuracy tradeoff finally translates into a suboptimal convergence accuracy.
\cite{karimireddy2021learning} provide concrete examples in which a median-type robust aggregator is biased in non-i.i.d. settings such as unbalanced data classes, multimodal distributions and skewed distributions.

Various aggregation methods have been proposed under this robust-accuracy tradeoff guidance.
\cite{pillutla2022robust, zuo2025federated} use an approximation of the geometric median to aggregate parameters produced by local SGD.
It can achieve Byzantine robustness with $\alpha=1/2$ tolerance, which is the theoretically optimal breakdown point.
Beyond the geometric median, which measures robustness with the $\ell_2$ distance, \cite{luan2024robust} introduce the maximum correntropy criterion,
exploiting its property of capturing all even-order moments.
\cite{karimireddy2021learning} designed a robust aggregator named centered clipping, which is adaptive to heterogeneity but at the price of elaborate parameter tuning. Later, in \cite{karimireddy2021byzantine}, they introduce bucketing, which could be combined with the usual robust aggregators and allows for more applicable parameter tuning due to its independence of the unknown degree of heterogeneity.
\cite{karimireddy2021byzantine,allouah2023fixing} randomly group $K$ quantities into several buckets and then take an average within the group as the representative.
By doing so, they reduce the variance among buckets, which leads to increased performance of common robust aggregators.
\cite{wu2020federated} use a stochastic averaged gradient in geometric median aggregation achieving variance reduction among honest workers.
To simultaneously reduce variance both within and across workers, \cite{peng2022byzantine} further combine a variance-reduced stochastic gradient on the worker side with a resampling technique on the master side.
However, due to the usage of resampling, their Byzantine tolerance $\alpha$ has been downgraded.
\cite{li2019rsa} propose to introduce a consensus $\ell_1$-norm penalization.
During the aggregation step, this penalization limits the impact of Byzantine workers from magnitude to abnormal size $|\cB|$.
They show convergence for both convex and nonconvex objectives \citep{li2019rsa, he2023c}.
Gradient normalization \citep{zuoefficient} is a similar method that can mediate the Byzantine corruption through compression.
\cite{murata2024simple} aim to limit the effect of Byzantine workers which are identified as honest workers mistakenly.
They screen out Byzantine workers through cached momentum, which also helps reduce variance inside each worker, and show that their method is
minimax optimal in accuracy over the loss function class with controlled heterogeneity.
By introducing a multi-dimensional Huber type gradient aggregator in gradient descent, \cite{zhao2024huber} show a linear-convergence rate in the strongly convex case.
However, their conclusions are based on exponentially decaying heterogeneity control.

Some works are particularly focused on high-dimensional cases.
By splitting the original gradient into smaller fragments along the dimension before aggregation, \cite{liu2023byzantine} achieve enhanced robustness in low-dimensional aggregation and use the fragments for worker selection and heterogeneity adaptation.
With a similar motivation for dimension reduction, \cite{acharya2022robust} select representative dimensions before aggregation and preserve a residual memory
to compensate for and prevent approximation error accumulation during the dimension selection.
\cite{data2023byzantine} use a covariance matrix spectral filtering technique for robust gradient aggregation, which cancels the $\sqrt{d}$ dependence on the error that is preserved in aggregation methods like the coordinatewise median or the trimmed mean and is undesirable in high dimensions.

\subsection{Main contributions}
The core contribution of this work is a methodological framework for federated learning.
We introduce convex hull search for federated Newton methods.
Workers propose local Newton estimates and evaluate a common set of candidates on their own data.
Minimizing the quadratic surrogate over the candidates' convex hull reduces to a quadratic program in their weights, which the server solves without collecting local Hessians.
The proposed CHS algorithm based on this framework is fast, accurate and robust.

Theoretically, we establish a local linear convergence bound for CHS under bounded perturbations to gradients and candidate evaluations, even when the initial hull excludes the Newton point.
With honest workers and optimization error $o_p((nK)^{-1/2})$, CHS shares the pooled estimator's limiting distribution which can be used for inference.

We also develop median convex hull search (MCHS) algorithm, which uses coordinatewise medians for both gradients and evaluation matrices as a more robust version of CHS algorithm. The corresponding theoretical guarantee is also investigated.

\subsection{Organization}
In Section 2, we introduce and build our algorithms incrementally. Section 3 establishes the corresponding convergence and inference guarantees for the proposed algorithms. In Section 4, extensive numerical experiments have been conducted to give an examination of our algorithm. A real data application is shown in Section 5 to guide the practical use, and Section 6 concludes the entire work.

\section{Method}
\subsection{Motivating example}
In this section, we introduce the standard distributed least squares problem which inspires the CHS (Convex Hull Search) method.
Assume we have a regression data set distributed on $[K]$ workers: $(\by_{k}\in\mathbb{R}^{n},\bX_{k}\in\mathbb{R}^{n\times p})$, $k\in[K]$, and we are interested in its least squares estimator $\widehat{\bbeta}=(\bX^\top\bX)^{-1}\bX^\top\by$, where $\bX=(\bX^\top_1, \cdots, \bX^\top_K)^\top$, $\by=(\by^\top_1, \cdots, \by^\top_K)^\top$. It is the minimizer of the unconstrained optimization problem:
\begin{align}
\widehat{\bbeta}=\argmin_{\bbeta\in\mathbb{R}^d} \frac{1}{K}\sum_{k=1}^K\|\by_k-\bX_k\bbeta\|^2.
\end{align}
Here the parameter dimension $d$ equals the data dimension $p$.
Denoting the local estimates by $\widehat{\bbeta}_k=(\bX_k^\top\bX_k)^{-1}\bX_k^\top\by_k$, $k\in[K]$, we can define its convex hull approximation
\begin{align}\label{chs_approximation_problem}
\widehat{\bbeta}_{\rm conv}=\argmin_{\bbeta\in{\rm conv}(\widehat{\bbeta}_1,\cdots,\widehat{\bbeta}_K)} \frac{1}{K}\sum_{k=1}^K\|\by_k-\bX_k\bbeta\|^2,
\end{align}
where ${\rm conv}(\widehat{\bbeta}_1,\cdots,\widehat{\bbeta}_K)=\{\sum_{k=1}^Kw_k\widehat{\bbeta}_k|w_k\geq0,\sum_{k=1}^Kw_k=1\}$. In the presence of heterogeneity, we can expect the event
\begin{equation*}
\cE_{\rm conv}=\left\{\widehat{\bbeta}\in{\rm conv}(\widehat{\bbeta}_1,\cdots,\widehat{\bbeta}_K)\right\},
\end{equation*}
to occur with high probability. If $\cE_{\rm conv}$ holds, certainly we have $\widehat{\bbeta}=\widehat{\bbeta}_{\rm conv}$. If $\cE_{\rm conv}$ does not hold,
$\widehat{\bbeta}_{\rm conv}$ should be close to $\widehat{\bbeta}$.
These facts make solving the convex hull approximation problem an accurate approximation.
On the other side, $\widehat{\bbeta}_{\rm conv}$ can be proved to be equivalent to the weighted aggregation of local estimates: $\widehat{\bbeta}(\widehat{\bw}) = \sum_{k=1}^K\widehat{w}_k\widehat{\bbeta}_k$, where the weights are obtained from the following weight optimization problem \citep{chen2026distributed}:
\begin{align}\label{weight_minimization}
\widehat{\bw}=\argmin_{\bw\in\cH_K} \bw^\top\left(\frac{1}{K}\sum_{k=1}^K\bSigma_k^\top\bSigma_k\right)\bw.
\end{align}
In (\ref{weight_minimization}), $\cH_K$ is the $K$-dimensional simplex and $\bSigma_k\in\mathbb{R}^{n\times K}$ is the prediction error matrix of $\widehat{\bbeta}_1,\cdots,\widehat{\bbeta}_K$ on the data of the $k$th worker. That is, the $m$th column of $\bSigma_k$ is the prediction error of $\widehat{\bbeta}_m$: $\by_k-\bX_k\widehat{\bbeta}_m$. The transmission of the squared prediction error matrix $\bSigma_k^\top\bSigma_k$ is at a cost of $O(K^2)$ which is less than the $O(d)$ cost of transmitting a parameter or gradient when $K\leq\sqrt{d}$.

Solving (\ref{weight_minimization}) for aggregation is robust since it decouples the parameter aggregation into two
independent steps: supply candidates and evaluate candidates.
In fact, for any given $M\in\mathbb{Z}^+$ candidate parameters $\bbeta_1,\cdots,\bbeta_M$, as long as $\bSigma_k$ is the prediction error matrix whose $m$th column is computed as $\by_k-\bX_k\bbeta_m, m\in[M]$, solving (\ref{weight_minimization}) in $\cH_M$ is equivalent to solving (\ref{chs_approximation_problem}) with the convex hull feasible region: ${\rm conv}(\bbeta_1,\cdots,\bbeta_M)$.
Suppose the workers report their squared prediction error matrices accurately.
The weight optimization problem, which can be viewed as an evaluation of candidate parameters based on all squared prediction error matrices, is robust to the bad candidate parameter in the convex hull and therefore makes it possible to try an aggressive candidate in our
algorithm design.
We name (\ref{weight_minimization}) the convex hull search method for the distributed least squares problem.

\subsection{Building blocks}

\subsubsection{Local quadratic approximation}
Consider a general twice continuously differentiable loss function $\ell$.
The global empirical loss $\cL_N(\btheta)$  is:
\begin{equation*}
\cL_N(\btheta)=\frac{1}{N}\sum_{k=1}^K\sum_{i=1}^{n}\ell(\bx_{ki},\btheta)=\frac{1}{K}\sum_{k=1}^K\cL_k(\btheta),
\end{equation*}
where $\btheta\in\mathbb{R}^d$ is a parameter, $\bx_{ki}\in\mathbb{R}^p$ is the $i$th observation on the $k$th worker, and
$\cL_k(\btheta)$ is the local empirical loss on the $k$th worker.
For simplicity, we have assumed $N=nK$.
Given an initial estimate $\widehat{\btheta}_0$, construct a quadratic approximation of $\cL_N(\btheta)$ at $\widehat{\btheta}_{0}$ using Taylor expansion:
\begin{align*}
\cL_N(\btheta)
& \approx
\frac{1}{K}\sum_{k=1}^K\cL_k(\widehat{\btheta}_0) + \bg_{k,0}^\top(\btheta-\widehat{\btheta}_0) + \frac{1}{2}(\btheta-\widehat{\btheta}_0)^\top\bH_{k,0}(\btheta-\widehat{\btheta}_0) \\
& = \frac{1}{2K}\sum_{k=1}^K\|\bH^{-\frac{1}{2}}_{k,0}\bg_{k,0}-\bH^{\frac{1}{2}}_{k,0}\widehat{\btheta}_0+\bH^{\frac{1}{2}}_{k,0}\btheta\|^2 +2\cL_k(\widehat{\btheta}_0)-\bg^\top_{k,0}\bH^{-1}_{k,0}\bg_{k,0},
\end{align*}
where we denote the gradient and Hessian matrix of the $k$th worker at $\widehat{\btheta}_0$ as $\bg_{k,0}:=\nabla \cL_k(\widehat{\btheta}_0)$, $\bH_{k,0}:=\nabla^2 \cL_k(\widehat{\btheta}_0)$. Removing terms unrelated to $\btheta$, we can obtain a least-squares type surrogate loss at $\widehat{\btheta}_0$:
\begin{equation*}
\widetilde{\cL}(\btheta|\widehat{\btheta}_0)
=\frac{1}{2K}\sum_{k=1}^K\|\underbrace{\bH^{-\frac{1}{2}}_{k,0}\bg_{k,0}-\bH_{k,0}^{\frac{1}{2}}\widehat{\btheta}_0}_{\widetilde{\by}_{k,0}}+\underbrace{\bH^{\frac{1}{2}}_{k,0}}_{-\widetilde{\bX}_{k,0}}\btheta\|^2 =\frac{1}{2K}\|\widetilde{\by}_{0}-\widetilde{\bX}_0\btheta\|^2
=\frac{1}{K}\sum_{k=1}^K\widetilde{\cL}_k(\btheta|\widehat{\btheta}_0),
\end{equation*}
where $\widetilde{\by}_{k,0}\in\RR^d$, $\widetilde{\bX}_{k,0}\in\RR^{d\times d}$ are the manually defined local regressor and response, $\widetilde{\by}_0=(\widetilde{\by}^\top_{1,0},\cdots,\widetilde{\by}^\top_{K,0})^\top$, $\widetilde{\bX}_{0}=(\widetilde{\bX}_{1,0}^\top,\cdots,\widetilde{\bX}_{K,0}^{\top})^\top$ are the corresponding global regressor and response data, and $\widetilde{\cL}_k(\btheta|\widehat{\btheta}_0)$ is the surrogate loss. Upon obtaining this surrogate loss, we can make an iteration by minimizing it:
\begin{equation}\label{LQA}
\btheta_0^N= \argmin\limits_{\btheta\in\mathbb{R}^d}\widetilde{\mathcal{L}}(\btheta|\widehat{\btheta}_{0}).
\end{equation}

\subsubsection{Gradient descent with convex hull search}
From Section 2.2.1, we see that after we manually define regressor and response data, the surrogate loss $\widetilde{\cL}(\btheta|\widehat{\btheta}_0)$ has a least-squares type. Therefore we can apply the CHS method introduced in Section 2.1 to minimize it. Specifically, each worker first computes its local estimate $\widehat{\btheta}_{k,0,0}=(\widetilde{\bX}_{k,0}^\top\widetilde{\bX}_{k,0})^{-1}\widetilde{\bX}_{k,0}^{\top}\widetilde{\by}_{k,0}$, $k\in[K]$, and then we take a weighted average of these local estimates:
\begin{equation}\label{pba_s}
\widehat{\btheta}_{0,0}(\widehat{\bw})=\sum_{k=1}^K\widehat{w}_k\widehat{\btheta}_{k,0,0},
\end{equation}
where the aggregation weight is obtained by
\begin{equation}\label{pba_s_weight}
\widehat{\bw}=\argmin_{\bw\in\cH_K}\frac{1}{2K}\left\|\widetilde{\by}_{0}-\widetilde{\bX}_{0}\widehat{\btheta}_{0,0}(\bw)\right\|^2=\argmin_{\bw\in\cH_K}\bw^\top\left(\frac{1}{2K}\sum_{k=1}^K\bSigma^{\top}_{k,0,0}\bSigma_{k,0,0}\right)\bw.
\end{equation}
$\mathcal{H}_K$ is the $K$-dimensional simplex, $\widehat{\btheta}_{0,0}(\bw)=\sum_{k=1}^Kw_k\widehat{\btheta}_{k,0,0}$, and $\bSigma_{k,0,0}$ is the corresponding $d\times K$ prediction error matrix of all the candidate estimates $\widehat{\btheta}_{k,0,0}$, $k\in[K]$ on the data $(\widetilde{\by}_{k,0},\widetilde{\bX}_{k,0})$ of the $k$th worker.
The combination weight $\widehat{\bw}$ should also be subscripted with $0,0$ and we omit it for simplicity.
If $K>\lfloor\sqrt{d}\rfloor-1$, to maintain an $O(d)$ communication cost for the squared prediction error matrix, we can randomly sample $\lfloor\sqrt{d}\rfloor-1$ candidate estimates from $\{\widehat{\btheta}_{k,0,0}, k\in[K]\}$ to implement CHS steps.
Here for clarity, we just include all $K$ candidates.
As we stated in Section 2.1, using the CHS method to solve the distributed least-squares problem enjoys two main advantages: firstly, it
facilitates the convergence by taking the parameter search space as the convex hull spanned by local estimates;
secondly, it is robust due to the data-driven aggregation weight which helps when a single step of CHS is not enough.

\begin{figure}[!htbp]
  \centering
  \includegraphics[width=.96\linewidth]{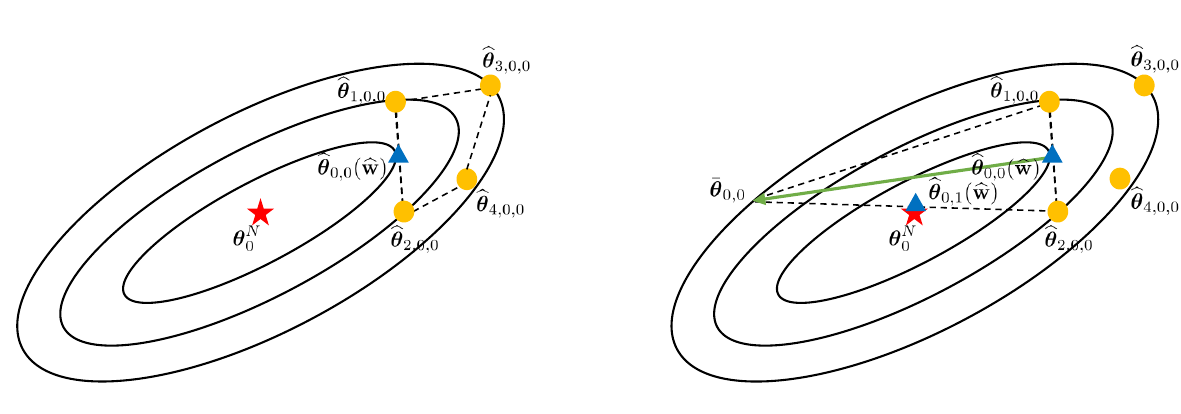}
  \caption{Illustration of the advantage of CHS in step size. Solid lines are contours of the surrogate loss. Dashed lines indicate the region of the convex hull spanned by candidate estimates. The green arrow is the negative gradient direction and its length indicates the step size.
  The left panel shows the last round of CHS. The right panel shows the next round of CHS.}
  \label{fig:chs_illustrate}
\end{figure}

Ideally, if $\cE_{\rm conv}$ holds, a single step of CHS can find $\btheta_0^N$ exactly.
However, there are cases in which the event $\cE_{\rm conv}$ may not hold.  In the first case, when $K>\lfloor\sqrt{d}\rfloor -1$, we only select $\lfloor\sqrt{d}\rfloor -1$ candidate estimates. The convex hull spanned by these candidate estimates is only a subspace of the convex hull spanned by the full $K$ estimates. So the chance of $\cE_{\rm conv}$ holding is reduced on this narrowed search area. The second case is that the Byzantine workers exist. The solution of the convex hull approximation problem $\widehat{\btheta}_{0,0}(\widehat{\bw})$ is disturbed by error messages sent by Byzantine workers. At this time, even if $\cE_{\rm conv}$ holds, we can still only arrive at $\widehat{\btheta}_{0,0}(\widehat{\bw})\approx \btheta_0^N$ under the effect of the contaminated squared prediction error matrix. Therefore, more iterations are needed to better approach the exact minimizer $\btheta_0^N$. After obtaining $\widehat{\btheta}_{0,0}(\widehat{\bw})$, the master distributes it to all workers to collect local gradients of the surrogate loss  $\widetilde{\bg}_{k,0,0}:=\nabla\widetilde{\cL}_k(\widehat{\btheta}_{0,0}(\widehat{\bw})|\widehat{\btheta}_{0})$, $k\in[K]$ and then uses these gradients to conduct one step of gradient descent:
\begin{equation}\label{candiate_update_rule1}
\bar{\btheta}_{0,0}=\widehat{\btheta}_{0,0}(\widehat{\bw})-\frac{\gamma}{K}\sum_{k=1}^K\widetilde{\bg}_{k,0,0},
\end{equation}
where $\gamma>0$ is a pre-specified step size. Then, replace the two candidate estimates with the smallest weights using two new estimates $\widehat{\btheta}_{0,0}(\widehat{\bw})$ and $\bar{\btheta}_{0,0}$, i.e.~update the candidate estimate set $\widehat{\btheta}_{k,0,1}$, $k\in[K]$ according to the following rule:
\begin{equation}\label{candiate_update_rule2}
\widehat{\btheta}_{k,0,1}=
\begin{cases}
\bar{\btheta}_{0,0} & k=k_1,k_1=\argmin_{i\in[K]} \widehat{w}_i, \\
\widehat{\btheta}_{0,0}(\widehat{\bw}) &k=k_2, k_2=\argmin_{i\in[K], i\neq k_1} \widehat{w}_i, \\
\widehat{\btheta}_{k,0,0}   & {\rm else}.
\end{cases}
\end{equation}
Local workers now can compute a new prediction error matrix $\bSigma_{k,0,1}$, $k\in[K]$ based on the updated candidate estimates $\widehat{\btheta}_{k,0,1}$, $k\in[K]$. Similarly, in the master, we find the best convex combination $\widehat{\btheta}_{0,1}(\widehat{\bw})$ by repeating the procedures presented in (\ref{pba_s})-(\ref{pba_s_weight}). $\widehat{\btheta}_{0,1}(\widehat{\bw})$ should approach $\btheta_0^N$ more than $\widehat{\btheta}_{0,0}(\widehat{\bw})$.
From $\widehat{\btheta}_{0,0}(\widehat{\bw})$ to $\widehat{\btheta}_{0,1}(\widehat{\bw})$, we name this process one step of the inner loop.
Conducting the inner loop $T$ times, we end up treating the final output as the minimizer of the surrogate loss:
\begin{equation*}
\widehat{\btheta}_{0,T}(\widehat{\bw}):=\widehat{\btheta}_{1}\approx\btheta_0^N= \argmin_{\btheta\in\RR^d}\widetilde{\cL}(\btheta|\widehat{\btheta}_{0}).
\end{equation*}
The step size $\gamma$ could be more aggressive than in standard gradient descent, which is beneficial to both convergence speed and tuning. This advantage is illustrated in Figure \ref{fig:chs_illustrate}. In the right panel of Figure \ref{fig:chs_illustrate}, we can see the step size shown with the green arrow is too large if the standard gradient descent update $\bar{\btheta}$ is adopted.
It even has a larger loss than the start point $\widehat{\btheta}_{0,0}(\widehat{\bw})$.
However, since CHS finds the parameter with the lowest loss within the convex hull, it leads to $\widehat{\btheta}_{0,1}(\widehat{\bw})$ which ignores the negative effect of a large step size and is very close to the target $\btheta_0^N$.

\subsubsection{Enhance robustness}
Two additional operations are introduced based on CHS to enhance its robustness.
The first is scaling the squared prediction error matrix by a factor $\Gamma>1$ before sending it to the master.
Since the Byzantine contamination is agnostic, the squared prediction error matrices transmitted by Byzantine workers are equal-dimensional quantities with arbitrary values.
Denote the squared prediction error matrices sent by Byzantine workers as $\bN_{k,0,0}, k\in\cB$. The weight optimization (\ref{pba_s_weight}) with $\Gamma$ changes to
\begin{equation}
\widehat{\bw}=\argmin_{\bw\in\cH_K}\bw^\top\left\{\frac{1}{2K}\left(\Gamma\sum_{k\in \cH}\bSigma^{\top}_{k,0,0}\bSigma_{k,0,0} + \sum_{k\in\cB} \bN_{k,0,0} \right)\right\}\bw.
\end{equation}
At this time, scaling up the squared prediction error matrix of normal workers will suppress the effect of Byzantine workers during the weight optimization and hence improve the robustness.
However, this only works in a contamination mode that is independent of the magnitude, for example, a Gaussian attack: $\bN_{k,0,0}$ is filled with i.i.d.~Gaussian entries.
If the contamination is dependent on the clean message, for example, $\bN_{k,0,0}=-\Gamma\bSigma_{k,0,0}^{\top}\bSigma_{k,0,0}$, the scaling factor also acts on the contaminated message and therefore makes no improvement.

The second is replacing the two communication channels with more robust aggregation.
For the gradient channel, we replace the average aggregated gradient in (\ref{candiate_update_rule1}) with
the coordinate-wise median:
\begin{equation}\label{candiate_median_update_rule1}
\bar{\btheta}_{0,0}=\widehat{\btheta}_{0,0}(\widehat{\bw})-\gamma\mathop{\rm med}(\widetilde{\bg}_{k,0,0}, k\in[K]),
\end{equation}
where ${\rm med}(\cdot)$ is the coordinate-wise median operator. Average aggregation obtains exactly the global gradient $\nabla\widetilde{\cL}(\widehat{\btheta}_{0,0}(\widehat{\bw})|\widehat{\btheta}_0)$, but it is fragile to the contamination such as extreme values sent by a Byzantine device. In contrast, coordinate-wise median aggregation is more robust but at the price of being biased for $\nabla\widetilde{\cL}(\widehat{\btheta}_{0,0}(\widehat{\bw})|\widehat{\btheta}_0)$
under data heterogeneity.
For the squared prediction error matrix channel, each worker transmits $\bR_{k,0,0}=\Gamma\bSigma^\top_{k,0,0}\bSigma_{k,0,0}$, and the master aggregates the reports according to
\begin{gather}
\widehat{\bS}_{0,0} = \text{med}\left(\frac{\bR^\top_{k,0,0}+\bR_{k,0,0}}{4\Gamma}, k\in[K]\right), \\
\bS_{0,0}^+=\bU\text{diag}\{\max(\lambda_j,0),j\in[K]\}\bU^\top, \quad
\widehat{\bS}_{0,0}=\bU\text{diag}(\lambda_j,j\in[K])\bU^\top,
\end{gather}
where the PSD (positive semi-definite) projection $\bS_{0,0}^+$ preserves convex weight optimization. Then solve the weight optimization problem
\begin{align}
\widehat{\bw}=\argmin_{\bw\in\cH_K}\bw^\top\bS_{0,0}^+\bw.
\end{align}
As established in Section 3, CHS requires explicit bounds on the perturbations introduced through gradient and evaluation matrix aggregation. By incorporating median aggregation into both steps, MCHS relaxes these requirements and admits an estimation error bound characterized by the dispersion of honest workers' reports and the proportion of Byzantine workers.
We name CHS with two median aggregations the MCHS (median convex hull search) algorithm.

\subsection{CHS and MCHS algorithms}

\IncMargin{1em}
\begin{algorithm}[!htbp]
    \setstretch{1.0}\small
    \setlength{\abovedisplayskip}{3pt}\setlength{\belowdisplayskip}{3pt}
    \SetAlgoLined
    \SetAlgoNlRelativeSize{-1}
    \SetNlSty{textbf}{}{:}
    \caption{Convex Hull Search Algorithm}\label{alg:chs}

    \Indentp{-1.35em}
    \KwIn{$\bX_{k},~k\in[K]$; $R, T\in\mathbb{Z}^+$; $\gamma>0;\Gamma\geq1$}
    \Indentp{1.35em}

    Get the initial estimate $\widehat{\btheta}_0={\rm med}(\argmin_{\btheta\in\RR^d}\cL_k(\btheta),k\in[K])$, then transmit $\widehat{\btheta}_0$ to workers \\
    \For{$r = 0, \ldots, R-1$}{
        \textbf{Workers:} Each worker regenerates its data according to $\widehat{\btheta}_r$:
                \begin{align*}
                \widetilde{\by}_{k,r}
                = \bH_{k,r}^{-\frac{1}{2}}\bg_{k,r}-\bH_{k,r}^{\frac{1}{2}}\widehat{\btheta}_{r}, \quad
                \widetilde{\bX}_{k,r}
                = -\bH_{k,r}^{\frac{1}{2}}
                \end{align*}
                and then transmits its local estimate $\widehat{\btheta}_{k,r,0}=(\widetilde{\bX}_{k,r}^{\top}\widetilde{\bX}_{k,r})^{-1}\widetilde{\bX}_{k,r}^{\top}\widetilde{\by}_{k,r}$ to the master \\
        \textbf{Master:} Establish the index set
                \begin{equation*}
                \cS_r=
                \begin{cases}
                [K] & K\leq \lfloor \sqrt{d} \rfloor - 1 \\
                \text{a random subsample of} ~[K]~ \text{with size}~ \lfloor \sqrt{d} \rfloor - 1   & \text{otherwise}
                \end{cases}
                \end{equation*}
                Construct the candidate estimate set $\{\widehat{\btheta}_{k,r,0}, k\in\cS_r\}\cup\widehat{\btheta}_r$, then
                transmit this candidate set to workers \\
        \For{$t = 0, 1, \ldots, T$}{
            \textbf{Workers:} Calculate $\Gamma\bSigma^{\top}_{k,r,t}\bSigma_{k,r,t}$, then transmit it to the master\\
            \textbf{Master:} Find the best convex combination $\widehat{\btheta}_{r,t}(\widehat{\bw})$ where
                    \begin{align*}
                    \widehat{\bw}
                    & =\argmin_{\bw\in\cH_{|\cS_r|+1}}\bw^\top\left(\frac{\Gamma}{2K}\sum_{k=1}^K\bSigma^{\top}_{k,r,t}\bSigma_{k,r,t}\right)\bw
                    \end{align*}
            \If{$t<T$}{
            \textbf{Master}: Transmit $\widehat{\btheta}_{r,t}(\widehat{\bw})$ to workers \\
            \textbf{Workers}: Calculate gradients $\widetilde{\bg}_{k,r,t}$, then transmit them to the master \\
            \textbf{Master}: Calculate $\bar{\btheta}_{r,t}$ according to (\ref{candiate_update_rule1}), then transmit $\bar{\btheta}_{r,t}$ and two substitution indices: $k_1=\argmin_{i\in[|\cS_r|+1]}\widehat{w}_i, k_2=\argmin_{i\in[|\cS_r|+1],i\neq k_1}\widehat{w}_i$ to workers \\
            \textbf{Workers}: Update the candidate estimate set according to (\ref{candiate_update_rule2})
            }
        }
        \textbf{Master}: Set $\widehat{\btheta}_{r+1}=\widehat{\btheta}_{r,T}(\widehat{\bw})$, then transmit $\widehat{\btheta}_{r+1}$ to workers.
    }

    \Indentp{-1.35em}
    \KwOut{$\widehat\btheta_R$}
    \Indentp{1.35em}
\end{algorithm}
\DecMargin{1em}

By now, two algorithms are proposed: CHS and MCHS.
The detailed steps of the CHS algorithm are summarized in Algorithm 1.
The MCHS algorithm, as a more robust version of CHS, differs from CHS at two communication channels with more robust median aggregation as stated in Section 2.2.3.
The outer loop receives the latest parameter $\widehat{\btheta}_r$ and then constructs the surrogate loss and regenerated data: $\widetilde{\by}_{k,r},\widetilde{\bX}_{k,r}$ as Section 2.2.1 stated.
The inner loop conducts multiple gradient descent updates with convex hull search as Section 2.2.2 stated.
Each candidate set is manually injected with the latest parameter: $\widehat{\btheta}_r$ at step 4 and $\widehat{\btheta}_{r,t}(\widehat{\bw})$ at step 11,
to make sure the iteration will not degenerate.
The main advantages of the CHS framework can be summarized as follows:
\begin{itemize}
  \item \textbf{Fast Convergence.} The fast convergence of CHS mainly benefits from the convex hull parameter search area. We design the convex hull from two facets. Before the inner loop, it is spanned by local estimates, which should contain or be close to the global surrogate minimizer $\btheta_{r}^N$. After we enter the inner loop, it is updated by $\bar{\btheta}_{r,t}$ and $\widehat{\btheta}_{r,t}(\widehat{\bw})$. The former can be viewed as an explorer, which tries to move the convex hull toward $\btheta_{r}^N$. The latter can be viewed as a guard, which makes sure the convex hull will not be further from $\btheta_{r}^N$ than at the last step.
  \item \textbf{Robustness.} As stated in Section 2.1, the decoupled candidate supply and evaluation mechanism makes CHS naturally more robust.
        It makes CHS and MCHS insensitive to bad candidates. Since each worker will evaluate all candidates on its own data, it is also more robust than aggregation based on a candidate and an evaluation both provided by itself, typically, weighted averaging directly by local standard error.
        During the algorithm design, the robustness is further enhanced by means of scaling and median aggregation.
\end{itemize}

The communication cost between worker and master at any step is at most $O(d)$ except when the master distributes the total candidate set which incurs
a communication cost of $O(|S_r|d)$.
It may be at most $O(d^{\frac{3}{2}})$ but is only needed once during each outer loop.
Therefore, most communication costs are controlled under the commonly used $O(d)$.

\section{Theoretical Property}
Recall $\bx_{ki}$ is the observation $i$ on worker $k$, $\ell(\bx,\btheta)$ is a twice continuously differentiable loss for $\btheta\in\RR^d$. Define empirical loss and minimizer
\begin{gather*} \cL_\cH(\btheta)=\frac{1}{|\cH|}\sum_{k\in\cH}\cL_k(\btheta), \quad
\widehat{\btheta}_\cH=\argmin_{\btheta\in\RR^d}\cL_\cH(\btheta),
\end{gather*}
where $\cH\subseteq[K]$ is the fixed honest set, $\cB=[K]\setminus\cH$ is the Byzantine set. The corresponding population loss and minimizer are
\begin{align*}
\cL_{\cH}^*(\btheta)=\frac{1}{|\cH|}\sum_{k\in\cH}\EE(\ell(\bx_{k1},\btheta)),
\quad
\btheta^*=\argmin_{\btheta\in\RR^d}\cL^*_{\cH}(\btheta).
\end{align*}
During the algorithm run, there are two channels that Byzantine workers can take effect.
One is surrogate gradient: honest worker transmit $\widetilde{\bg}_{k,r,t}$ while
Byzantine workers transmit arbitrary vectors $\bb_{k,r,t}$ of the same dimension.
The other is squared prediction error matrix:
honest workers transmit $\Gamma\bSigma_{k,r,t}^\top\bSigma_{k,r,t}$ while Byzantine workers transmit arbitrary matrices $\bN_{k,r,t}$ of the same dimension.
For these two channels, define total corruption
\begin{align*}
\be_{r,t}=\frac{1}{|\cH|}\sum_{k\in\cB}\bb_{k,r,t}, \quad
\bA_{r,t}=\frac{1}{2}\left(\sum_{k\in\cB}\bN_{k,r,t}+\bN_{k,r,t}^\top\right).
\end{align*}
We next give the convergence rate of CHS algorithm under finite corruption budget.

\begin{con}[Empirical Newton regularity]
There is a radius $r_0>0$ and constants $0<\mu\leq L<\infty$ and $M<\infty$ such that, on an event $\cE_H$ with probability at least $1-\delta_H$,
\begin{gather*}
\mu\bI \preceq \nabla^2\cL_\cH(\btheta) \preceq L\bI,
\quad
\btheta\in\mathbb{B}(\widehat{\btheta}_\cH,r_0), \\
\|\nabla^2\cL_\cH(\btheta)-\nabla^2\cL_\cH(\btheta')\|
\leq
M\|\btheta-\btheta'\|,
\quad
\btheta,\btheta'\in\mathbb{B}(\widehat{\btheta}_\cH,r_0).
\end{gather*}
For every honest worker $k$ and every $\btheta$ in this ball, $\nabla^2\cL_k(\btheta)$ is positive definite, so the inverse square roots and local Newton candidates are well defined. The population target $\btheta^*$ lies in this ball.
\end{con}

\begin{con}[Independent heterogeneous samples and sub-Gaussian scores]
The observations on honest workers are independent.
For every unit vector $\bu\in\RR^d$, every $k\in\cH$ and every $t\in\RR$,
\begin{align*}
\EE \big[\exp\left(t\bu^\top\{\nabla\ell(\bx_{k1},\btheta^*)-\EE[\nabla\ell(\bx_{k1},\btheta^*)]\} \right)\big]
\leq
\exp\left(\frac{\sigma^2t^2}{2}\right).
\end{align*}
\end{con}

\begin{con}[Bounded corruption]
Uniformly over all outer and inner steps, the Byzantine message subject to these displayed bounds
\begin{align}
\|\be_{r,t}\|\leq \varepsilon_g, \qquad  \frac{\|\bA_{r,t}\|}{\Gamma(1-\alpha)K}\leq\zeta_\cQ.
\end{align}
\end{con}

\begin{con}[Step size]
The CHS endpoint step satisfies: $\gamma\geq\frac{1}{(1-\alpha)L}$.
\end{con}

\begin{thm}[Convergence rate of bounded-corruption CHS]
Suppose Condition 1-4 hold, define
\begin{align*}
\rho=1-\frac{\mu}{L}, \quad
a_T=\sqrt{\frac{L}{\mu}}\rho^{\frac{T}{2}}, \quad
q_T=\frac{1+a_T}{2}, \quad
r_T=\frac{\mu(1-a_T)}{M(1+a_T)}, \quad
b=\frac{\varepsilon_g}{\mu}+\frac{2\sqrt{L\zeta_\cQ}}{\mu}.
\end{align*}
Choose $T$ so that $a_T<1$ and assume
\begin{align}\label{eq:neighborhood_induction_condition}
\left\|\widehat{\btheta}_0-\widehat{\btheta}_\cH\right\|
\leq
\min\{r_0,r_T\}, \quad
b\leq (1-q_T)\min\{r_0,r_T\}.
\end{align}
Then for all $R\geq0$, with probability at least $1-\delta_H$
\begin{align}\label{eq:chs_deterministic_rate}
\left\|\widehat{\btheta}_R-\widehat{\btheta}_\cH\right\|
\leq
q_T^R\left\|\widehat{\btheta}_0-\widehat{\btheta}_\cH\right\|+\frac{1-q_T^R}{1-q_T}b.
\end{align}
Moreover, for every $\delta\in(0,1)$, with probability at least $1-\delta-\delta_H$,
\begin{align}\label{eq:chs_stochastic_rate}
\left\|\widehat{\btheta}_R-\btheta^*\right\|
\leq
q_T^R\left\|\widehat{\btheta}_0-\widehat{\btheta}_\cH\right\|+\frac{1-q_T^R}{1-q_T}b
+
\frac{4\sqrt{2}\sigma}{\mu}\sqrt{\frac{d\log5+\log\frac{2}{\delta}}{n|\cH|}}.
\end{align}
\end{thm}

\textbf{Honest case and the role of inner step} $T$.
When $\alpha=0$, it means there no Byzantine workers $\cB=\emptyset$, hence $\varepsilon_g=\zeta_\cQ=0$. Theorem 1 then gives finite-$T$ linear convergence to the global empirical minimizer plus the usual $\sqrt{d/(nK)}$ statistical error. Define $\kappa=L/\mu$, the inner contraction factor is
$a_T=\sqrt{\kappa}\left(1-1/\kappa\right)^{T/2}$
thus a sufficient explicit lower bound for $a_T<1$ is
\begin{align}
T>\frac{\log\kappa}{-\log\left(1-\frac{1}{\kappa}\right)}.
\end{align}
As $T$ increase, $a_T$ decrease. In the ideal limit in which the surrogate is solved exactly, the usual local quadratic Newton convergence rate remains.
Theorem 1 is a worst-case result which is independent of whether the sampled local candidates are close to the surrogate minimizer. This is useful because the claimed high-probability convex-hull containment event is not needed.

\textbf{Why a large step size can be safe.}
Condition 4 is a lower bound on the endpoint length, not the usual upper bound imposed on a direct gradient-descent update.
It is aim to introduce a safe point $\widehat{\btheta}_{r,t}-\frac{1}{(1-\alpha)L}\widetilde{\bg}_{r,t}$ which is contained in the line segment: ${\rm conv}(\widehat{\btheta}_{r,t}, \bar{\btheta}_{r,t})$.
The weight optimization then selects a point that is no worse than this safe point, up to $\zeta_\cQ$, thus provide a worst case convergence guarantee. This is the rigorous theoretic backup that an
aggressive $\gamma$ is compatible with convergence.
However, it does not imply an arbitrarily large endpoint is always safe when the squared prediction error matrix channel is unrestricted.

\textbf{Effect of the scaling factor} $\Gamma$.
From Theorem 1, we see $b$ determines a convergence floor.
When the Byzantine budget $\zeta_\cQ$ is independent of $\Gamma$,
the floor decreases as $\Gamma^{-1/2}$.
However, if a Byzantine worker can observe $\Gamma$ and send a matrix whose norm grows proportionally to $\Gamma$, then the floor
does not decrease.
This exactly separates Gaussian contamination from sign-flip contamination which we will see later in the simulation.
Scaling is therefore not a defense against unrestricted Byzantine messages.

We next establish asymptotic normality of CHS algorithm.
For simplicity, we consider the case that all workers being honest i.e. $\alpha=0$. If $\alpha\neq0$, the asymptotic normality can still hold if the convergence floor $b$ caused by corruption becomes negligible as total sample size $N$ goes to infinity.
Let $N = nK \rightarrow\infty$, with $d$ fixed; $K$ may be fixed or grow.
Write
\begin{align*}
\cL_N(\btheta)=\frac{1}{nK}\sum_{k=1}^K\sum_{i=1}^n\ell(\bx_{ki},\btheta),\quad
\cL_N^*(\btheta)=\frac{1}{K}\sum_{k=1}^K\EE(\ell(\bx_{ki},\btheta)).
\end{align*}
let $\widehat{\btheta}_N$ and $\btheta_N^*$ be empirical and population minimizers respectively.
Note here we add a subscript $N$ to encode their relationship to $N$.
For notation simplicity, define
\begin{gather*}
\bpsi_{ki,N}=\nabla\ell(\bx_{ki},\btheta_N^*), \quad
\bm_{k,N}=\EE(\bpsi_{k1,N}), \quad
\bxi_{ki,N}=\bpsi_{ki,N}-\bm_{k,N}, \\
\bB_N=\frac{1}{K}\sum_{k=1}^K\cov(\bpsi_{k1,N}), \quad
\bH_N=\frac{1}{K}\sum_{k=1}^K\EE(\nabla^2\ell(\bx_{k1},\btheta^*_N)),\quad
\bG_N=\sqrt{N}\nabla\cL_N(\btheta_N^*).
\end{gather*}

\begin{con}[sub-Gaussian scores uniform on $N$]
The observations on all workers are independent.
For every unit vector $\bu\in\RR^d$, every $k\in[K]$, every $N\in\mathbb{Z}_+$ and every $t\in\RR$,
\begin{align*}
\EE \big[\exp\left(t\bu^\top\{\nabla\ell(\bx_{k1},\btheta_N^*)-\EE[\nabla\ell(\bx_{k1},\btheta_N^*)]\} \right)\big]
\leq
\exp\left(\frac{\sigma_1^2t^2}{2}\right).
\end{align*}
\end{con}

\begin{con}[limit behavior]
There exist $\bB\succeq0, \bH\succ 0$, such that $\|\bB_N-\bB\|\rightarrow0, \|\bH_N-\bH\|\rightarrow0$ and $\|\nabla^2\cL_N(\btheta_N^*)-\bH_N\|\stackrel{p}{\rightarrow} 0$.
\end{con}

\begin{thm}[Asymptotic normality of honest CHS]
Assume Condition 5,6 hold, Condition 1,4 hold with $\alpha=0$ and $\PP(\cE_H)\rightarrow 1$. Also assume other conditions stated in Theorem 1 hold.  If
\begin{align}\label{eq:outer_iteration_requirement}
\sqrt{N}q_T^{R_N}\left\|\widehat{\btheta}_{0}-\widehat{\btheta}_N\right\|=o_p(1),
\end{align}
then we have
\begin{align}
\sqrt{N}(\widehat{\btheta}_{R_N}-\btheta_N^*)\stackrel{d}{\rightarrow}\cN(0,\bH^{-1}\bB\bH^{-1}).
\end{align}
\end{thm}

Based on Theorem 2, to establish the confidence interval of CHS, we can use plug-in estimator for $\bB$ and $\bH^{-1}$.
(\ref{eq:outer_iteration_requirement}) states the requirement on initial parameter gap and steps on outer iteration.
For example, if $\|\widehat{\btheta}_0-\widehat{\btheta}_N\|=o_p(1)$, any fixed $\eta>0$ and
\begin{align*}
R_N\geq\left\lceil\frac{(\frac{1}{2}+\eta)\log N}{\log \frac{1}{q_T}}\right\rceil
\end{align*}
will satisfy (\ref{eq:outer_iteration_requirement}).

Next we derive the convergence rate of MCHS algorithm. For notation simplicity, define
\begin{gather*}
\cQ_r(\btheta)=\frac{1}{|\cH|}\sum_{k\in\cH}Q_{k,r}(\btheta), \qquad \cQ_{k,r}(\btheta)=\frac{1}{2}\|\bH_{k,r}^{-\frac{1}{2}}\bg_{k,r}-\bH^{\frac{1}{2}}_{k,r}\widehat{\btheta}_r+\bH_{k,r}^{\frac{1}{2}}\btheta\|^2. \\
\bS_{\cH,r,t}=\frac{1}{|\cH|}\sum_{k\in\cH}\bS_{k,r,t}, \qquad
\bS_{k,r,t}=\frac{1}{2}\bSigma_{k,r,t}^\top\bSigma_{k,r,t}.
\end{gather*}
we introduce an extra condition to control the variance between honest workers:
\begin{con}[Bounded honest dispersion]
Define the event $\cE_\cD$: uniformly over all steps $r,t$,
\begin{gather}
\frac{1}{|\cH|}\sum_{k\in\cH}\|\nabla\cQ_{k,r}(\widehat{\btheta}_{r,t}(\widehat{\bw}))
- \nabla \cQ_r(\widehat{\btheta}_{r,t}(\widehat{\bw})) \|^2 \leq V_g^2, \\
\frac{1}{|\cH|}\sum_{k\in\cH}\|\bS_{k,r,t}-\bS_{\cH,r,t}\|_F^2 \leq V_S^2,
\end{gather}
where $V_g,V_s$ are deterministic and independent of Byzantine attacks messages. $\cE_D$ hold with probability at least $1-\delta_D$.
\end{con}

\begin{thm}[Convergence rate of MCHS under bounded honest dispersion]
Suppose Condition 1,2,4,7 and statement in Theorem 1 hold
with
\begin{align*}
b_{\rm MCHS}=\frac{V_g}{\mu\sqrt{1-2\alpha}}+\frac{2}{\mu}\sqrt{\frac{2LV_S}{\sqrt{1-2\alpha}}}.
\end{align*}
Then for all $R\geq0$, with probability at least $1-\delta_H-\delta_D$
\begin{align}
\left\|\widehat{\btheta}_R-\widehat{\btheta}_\cH\right\|
\leq
q_T^R\left\|\widehat{\btheta}_0-\widehat{\btheta}_\cH\right\|+\frac{1-q_T^R}{1-q_T}b_{\rm MCHS}.
\end{align}
Moreover, for every $\delta\in(0,1)$, with probability at least $1-\delta-\delta_H-\delta_D$,
\begin{align}\label{eq:mchs_stochastic_rate}
\left\|\widehat{\btheta}_R-\btheta^*\right\|
\leq
q_T^R\left\|\widehat{\btheta}_0-\widehat{\btheta}_\cH\right\|+\frac{1-q_T^R}{1-q_T}b_{\rm MCHS}
+
\frac{4\sqrt{2}\sigma}{\mu}\sqrt{\frac{d\log5+\log\frac{2}{\delta}}{n|\cH|}}.
\end{align}
\end{thm}

In Theorem 3, we have excluded the Condition 3 for bounded corruption. The bias term $b_{\rm MCHS}$ now has explicit dependence
on convexity ($\mu$), smoothness ($L$), heterogeneity ($V_S,V_g$) and contamination proportion ($\alpha$). $b_{\rm MCHS}$ also implies
a convergence floor, which will not disappear as sample size or iteration steps goes to infinnity.
Compared to CHS, when there is no Byzantine worker, i.e. $\alpha=0$,
$b_{\rm MCHS}$ still preserves while the bias term $b$ in CHS disappear.
This is the price for introducing median aggregation under data heterogeneity which is also verified later in simulation study.

Condition 7 characterizes the dispersion of honest workers' surrogate gradients and evaluation matrices along the iterates and candidate sets generated by MCHS. Although these quantities are computed by honest workers, they may depend on the messages transmitted by Byzantine workers through the candidate generation procedure. In particular, an extreme candidate proposal can enlarge the discrepancies among honest workers' evaluation matrices.
Consequently, an honest majority alone does not guarantee Condition 7. The condition requires that the dispersion of honest reports remain uniformly controlled by constants independent of the Byzantine messages throughout the optimization procedure.
Therefore Theorem 3 only provides a conditional robustness guarantee under this requirement, it does not establish robustness to arbitrary Byzantine messages. Whether MCHS itself can tolerate such arbitrary messages remains open, since a violation of Condition~7 alone does not imply that the estimator fails.

\section{Simulation Study}\label{sec:simulation}
\subsection{Accuracy, speed and robustness}
In this section, the proposed CHS and MCHS algorithms are evaluated on synthetic data thoroughly. Two classical machine learning methods, logistic regression (smooth and convex) and LAD (Least Absolute Deviation) regression (non-smooth and convex), are involved. The competing algorithms include CC (Centered Clipping) \citep{karimireddy2021byzantine}, RSA (Robust Stochastic Aggregation) \citep{li2019rsa}, and RFA (Robust Federated Aggregation)  \citep{pillutla2022robust}, which are all designed for robust federated learning. The overall goal is to examine and compare the speed and accuracy (bias when the algorithm converges) of our methods in different settings of $d$, $K$, $\alpha$ and the Byzantine contamination mode under a fixed total sample size $N$. The Byzantine contamination mode includes:
\begin{itemize}
  \item Gaussian contamination: any quantity transmitted by a Byzantine worker to the master is replaced with a quantity of equal dimension filled with entries independently following an $N(0, 400)$ distribution.
  \item Sign-flip contamination: the sign of any quantity transmitted by a Byzantine worker to the master has been reversed.
\end{itemize}
The evaluation metric is log relative risk: $\log\left(\frac{\|\widehat{\btheta}-\btheta^*\|}{\|\widehat{\btheta}_\cH-\btheta^*\|}\right)$ where for $\btheta^*$ we used the pre-specified true parameter which is certainly the population risk minimizer.
Mark the time point when the master sends any information to workers as the start of a round of communication and the time point when the master receives any information sent back by workers as the end of this communication. By such a definition, the communication budgets of all benchmark methods are aligned at $O(d)$ in each communication round while CHS and MCHS may exceed this budget only when they transmit all candidate parameters in each outer loop. We record the evolution of log relative risk over rounds of communication to display the efficiency of communication usage. If the log relative risk of one algorithm decreases faster as the number of rounds of communication increases, then communication efficiency should also imply less running time in most practical situations since communication is usually the main bottleneck of federated computing.

\medskip

\noindent{\textbf{Example 1. Logistic regression (smooth and convex)}} This example considers the fundamental supervised learning task: logistic regression. Given training samples $\{(\bx_i,y_i),i\in[n]\}$ where $\bx_i\in\mathbb{R}^p$ is a $p$-dimensional covariate and $y_i\in\{0,1\}$ is a binary response, logistic regression models the relationship between covariates and the response as
\begin{equation*}
\PP\left\{y_i=1|\bx_i\right\}=\frac{1}{1+e^{-\bx_i^\top\btheta}}.
\end{equation*}

\begin{figure}[H]
  \centering
  \includegraphics[trim=17bp 6bp 42bp 22bp,clip,width=.405\linewidth]{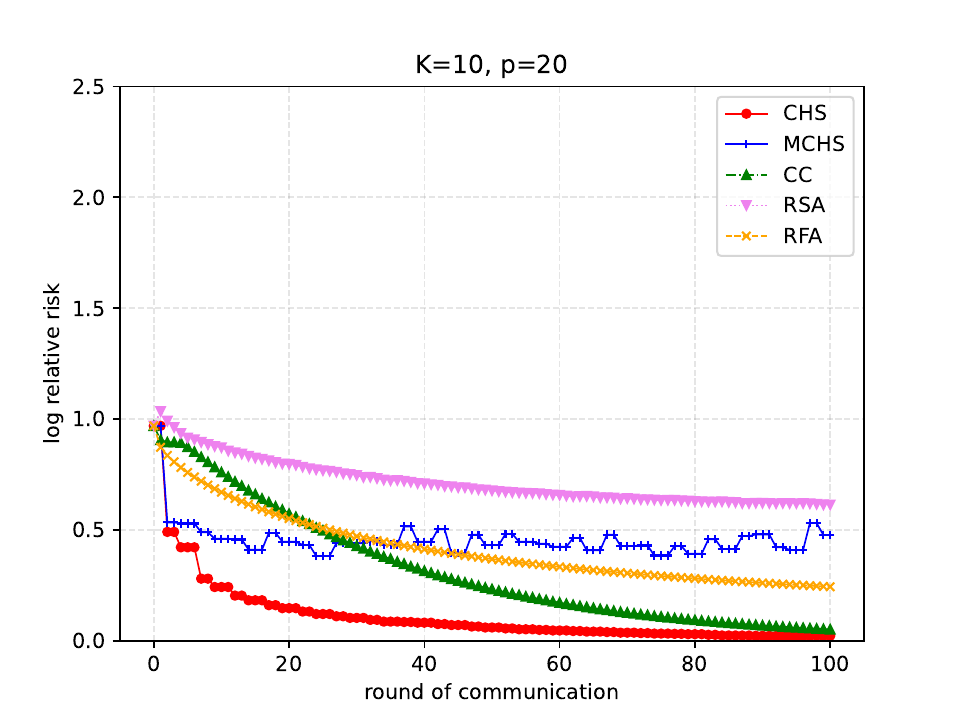}\hspace{.012\linewidth}%
  \includegraphics[trim=17bp 6bp 42bp 22bp,clip,width=.405\linewidth]{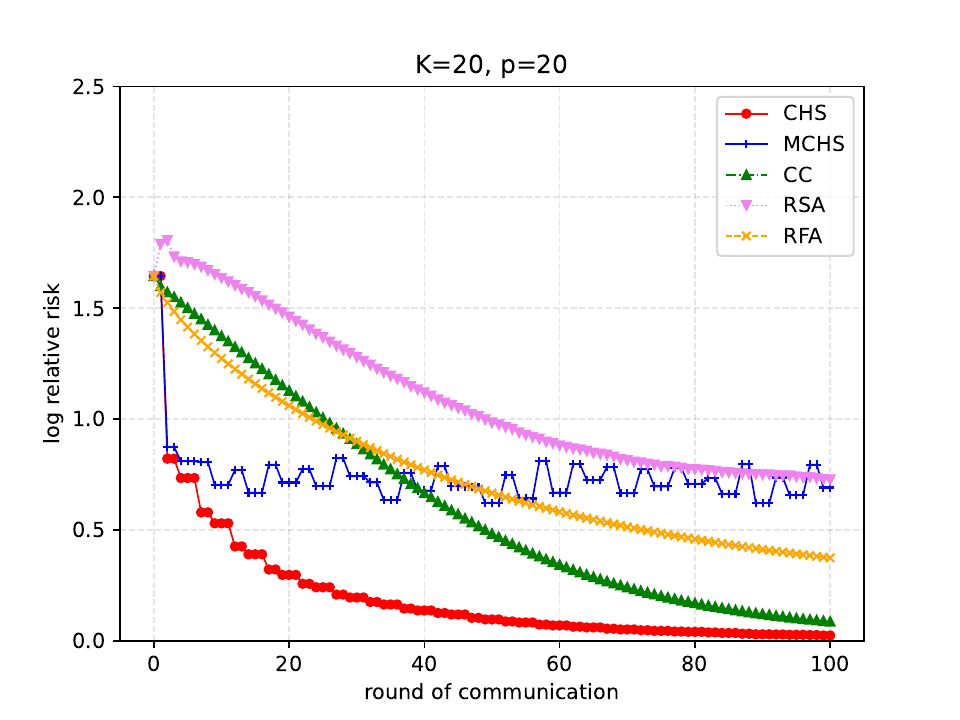}\par\vspace{3pt}
  \includegraphics[trim=17bp 6bp 42bp 22bp,clip,width=.405\linewidth]{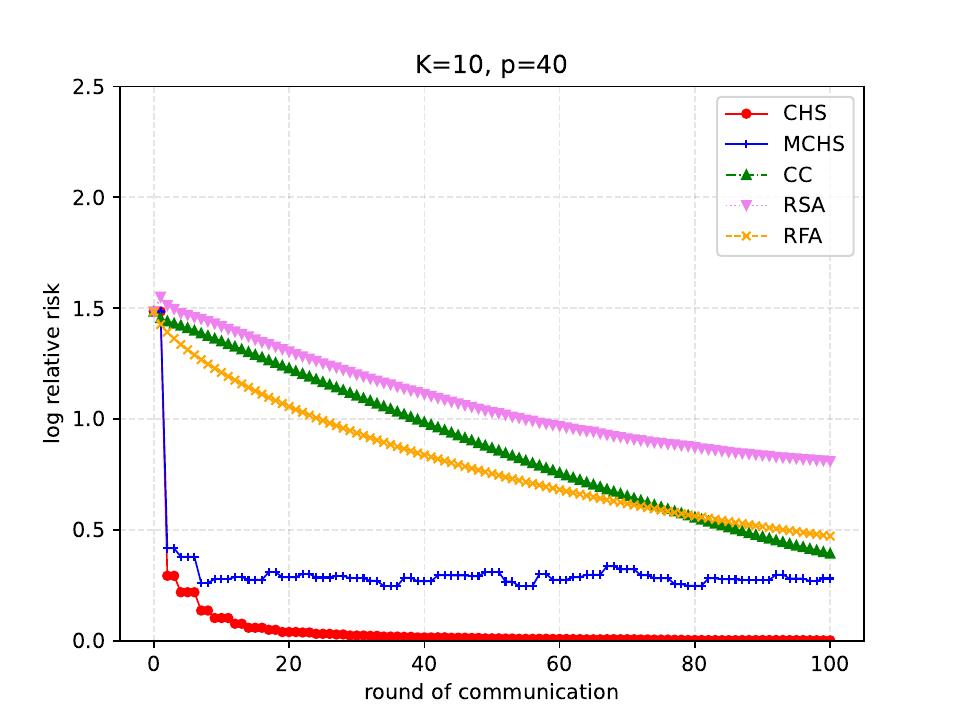}\hspace{.012\linewidth}%
  \includegraphics[trim=17bp 6bp 42bp 22bp,clip,width=.405\linewidth]{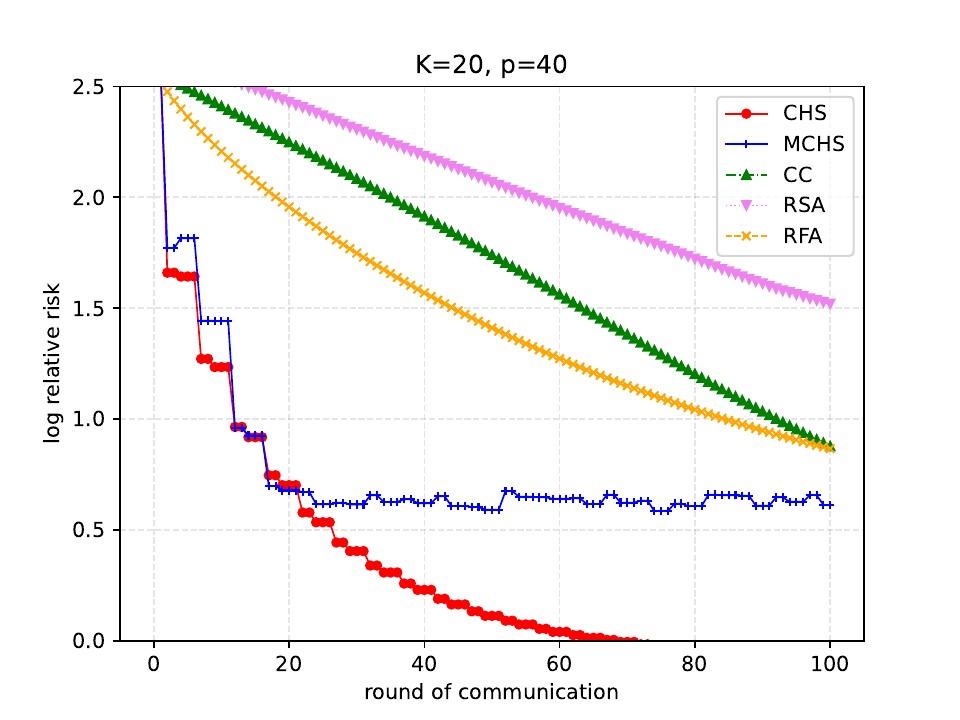}\par\vspace{3pt}
  \caption{The convergence process of logistic regression with no Byzantine device.}
  \label{fig_logistic_0}
\end{figure}

\begin{figure}[p]
  \centering
  \includegraphics[trim=17bp 6bp 42bp 22bp,clip,width=.405\linewidth]{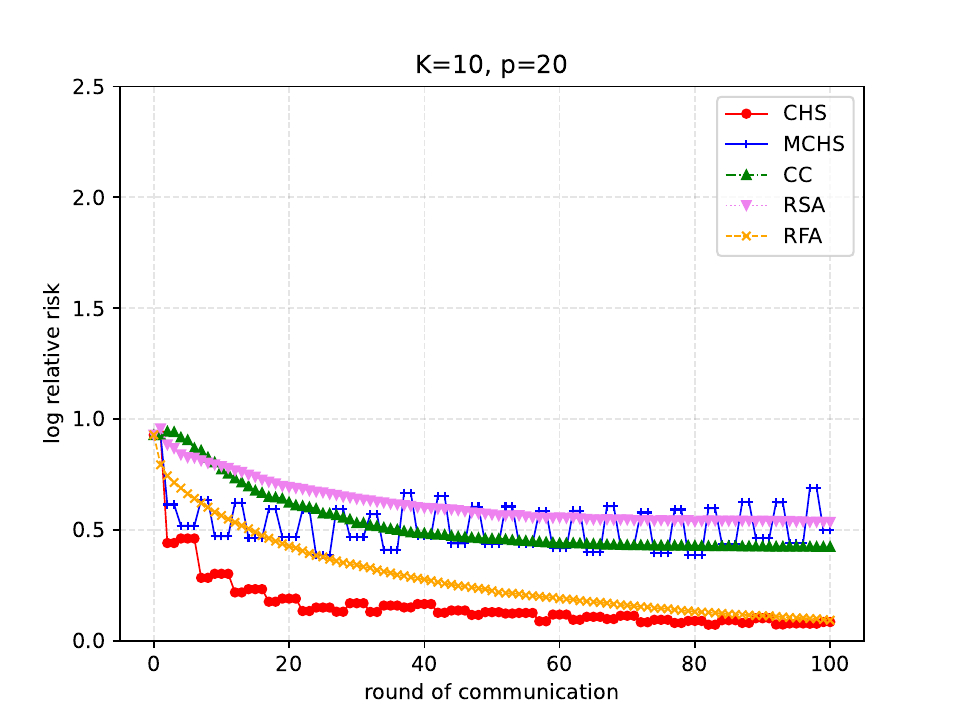}\hspace{.012\linewidth}%
  \includegraphics[trim=17bp 6bp 42bp 22bp,clip,width=.405\linewidth]{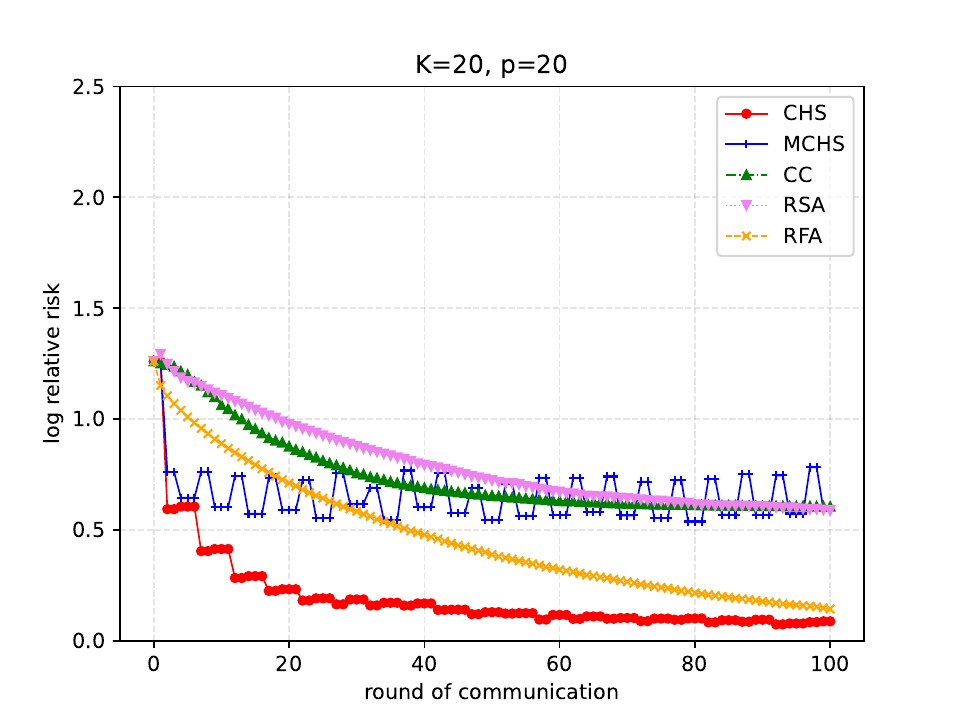}\par\vspace{3pt}
  \includegraphics[trim=17bp 6bp 42bp 22bp,clip,width=.405\linewidth]{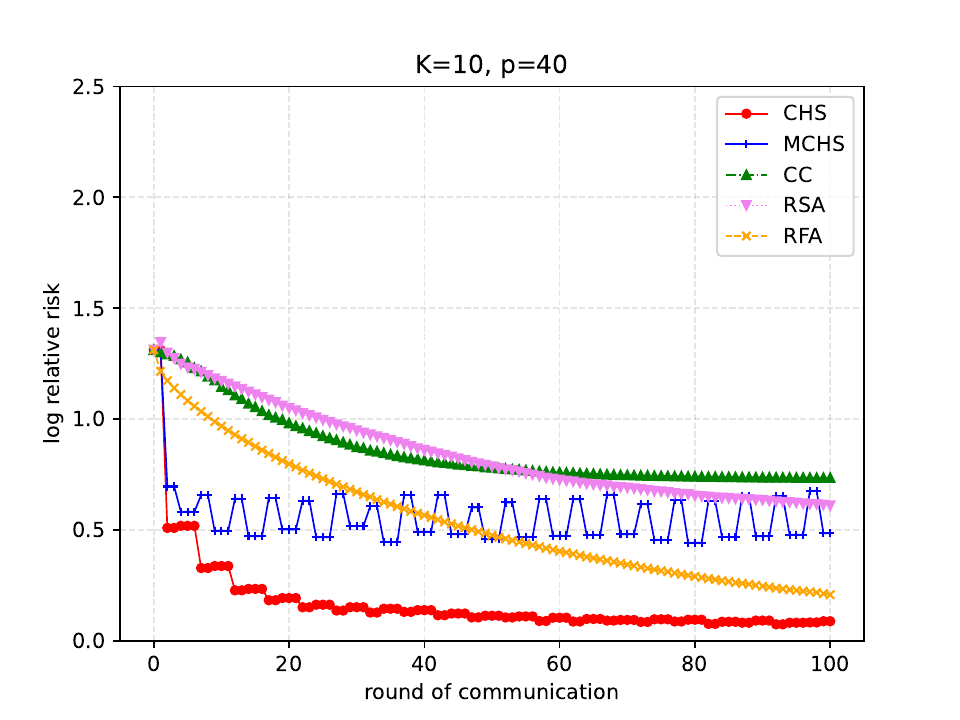}\hspace{.012\linewidth}%
  \includegraphics[trim=17bp 6bp 42bp 22bp,clip,width=.405\linewidth]{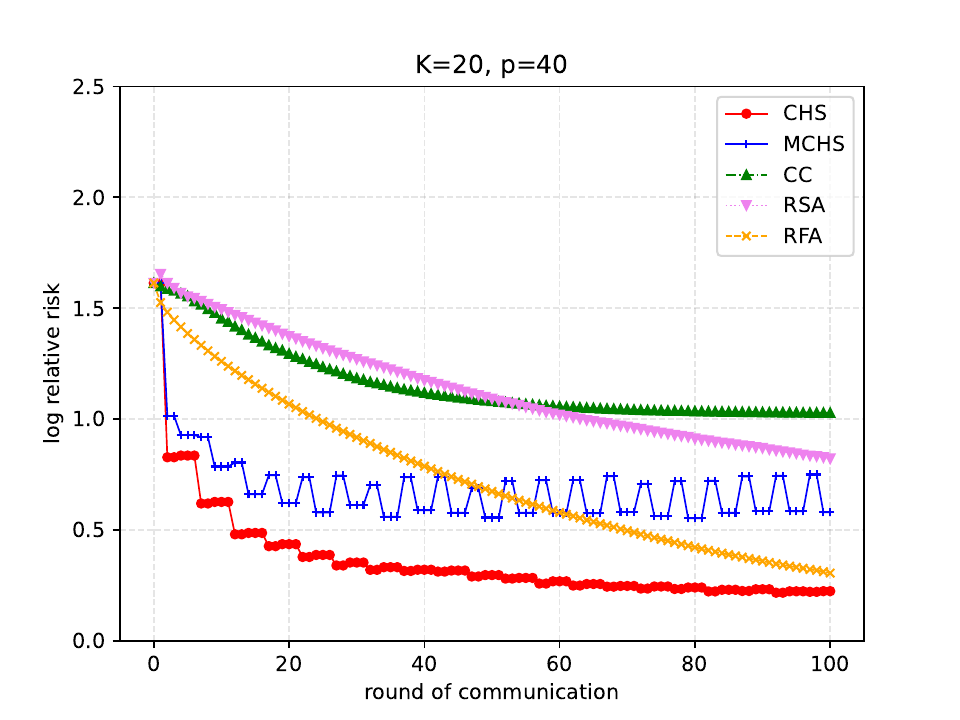}\par\vspace{3pt}
  \caption{The convergence process of logistic regression with a Gaussian attack, $\alpha=0.1$.}
  \label{fig_logistic_0.1_gaussian}
\end{figure}

\begin{figure}[p]
  \centering
  \includegraphics[trim=17bp 6bp 42bp 22bp,clip,width=.405\linewidth]{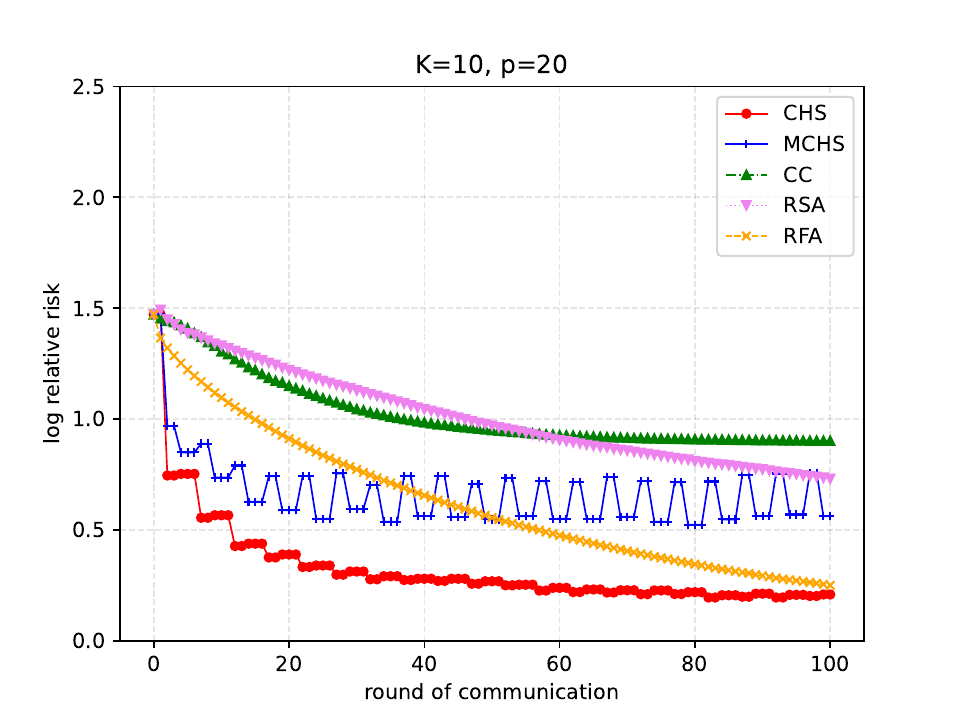}\hspace{.012\linewidth}%
  \includegraphics[trim=17bp 6bp 42bp 22bp,clip,width=.405\linewidth]{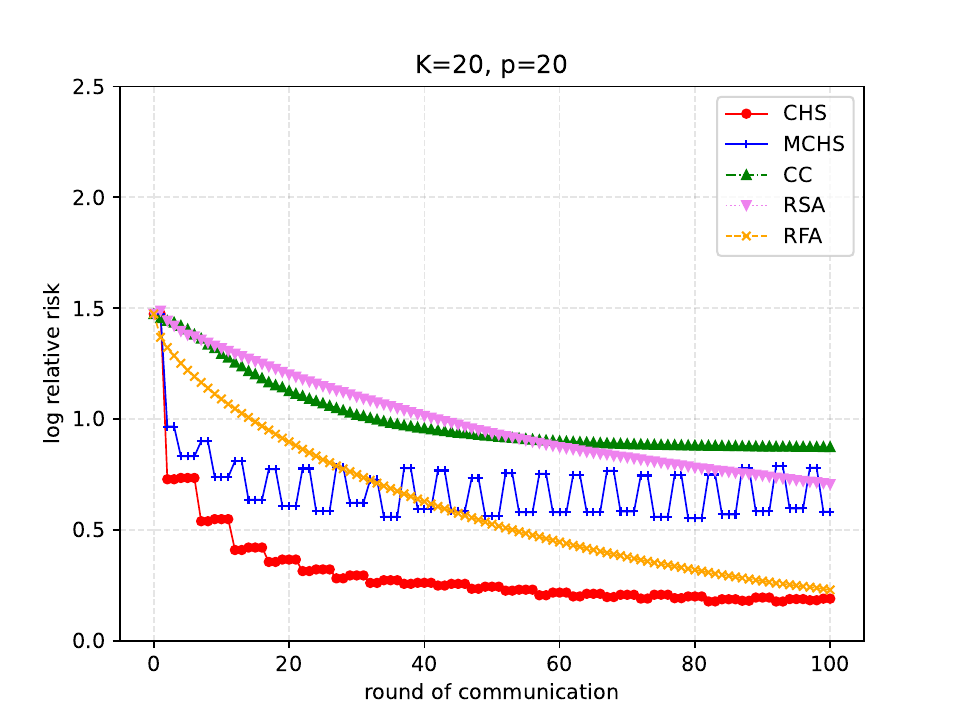}\par\vspace{3pt}
  \includegraphics[trim=17bp 6bp 42bp 22bp,clip,width=.405\linewidth]{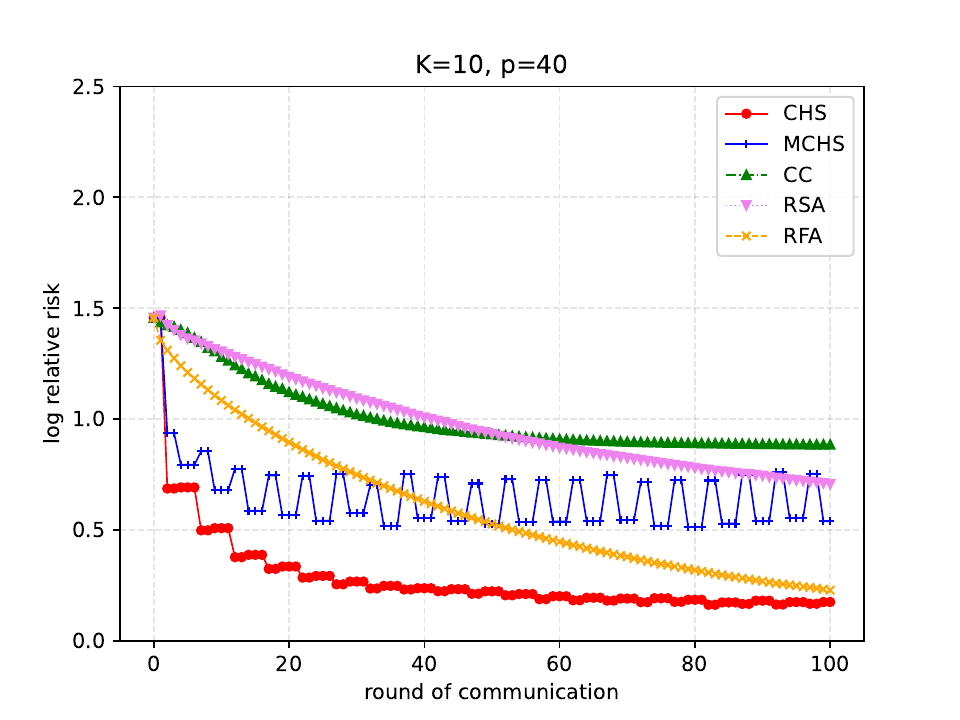}\hspace{.012\linewidth}%
  \includegraphics[trim=17bp 6bp 42bp 22bp,clip,width=.405\linewidth]{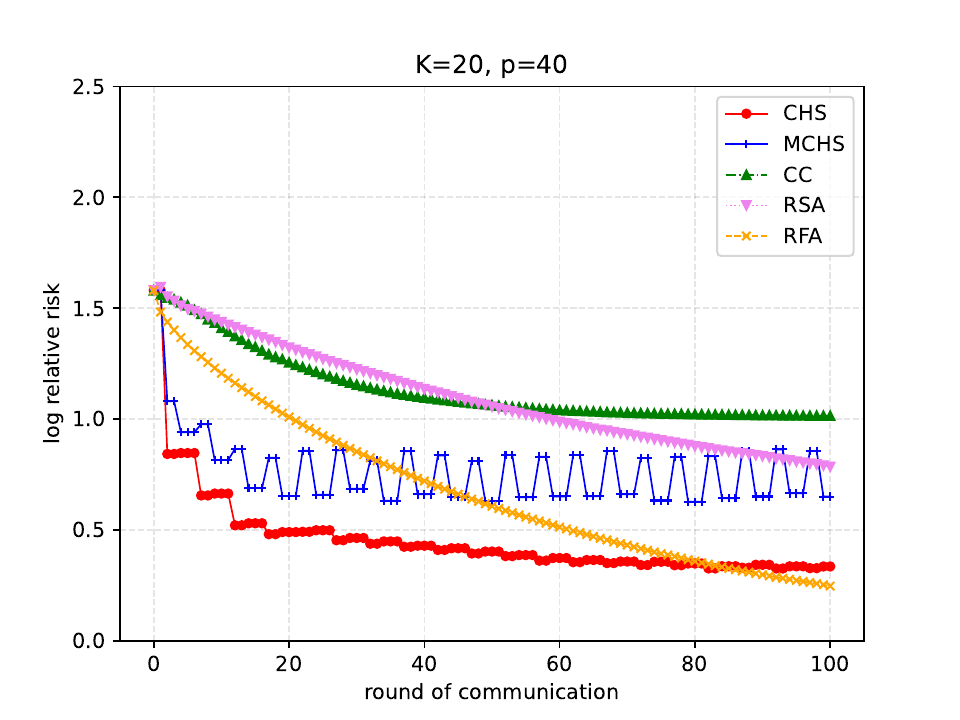}\par\vspace{3pt}
  \caption{The convergence process of logistic regression with a Gaussian attack, $\alpha=0.2$.}
  \label{fig_logistic_0.2_gaussian}
\end{figure}

\begin{figure}[p]
  \centering
  \includegraphics[trim=17bp 6bp 42bp 22bp,clip,width=.405\linewidth]{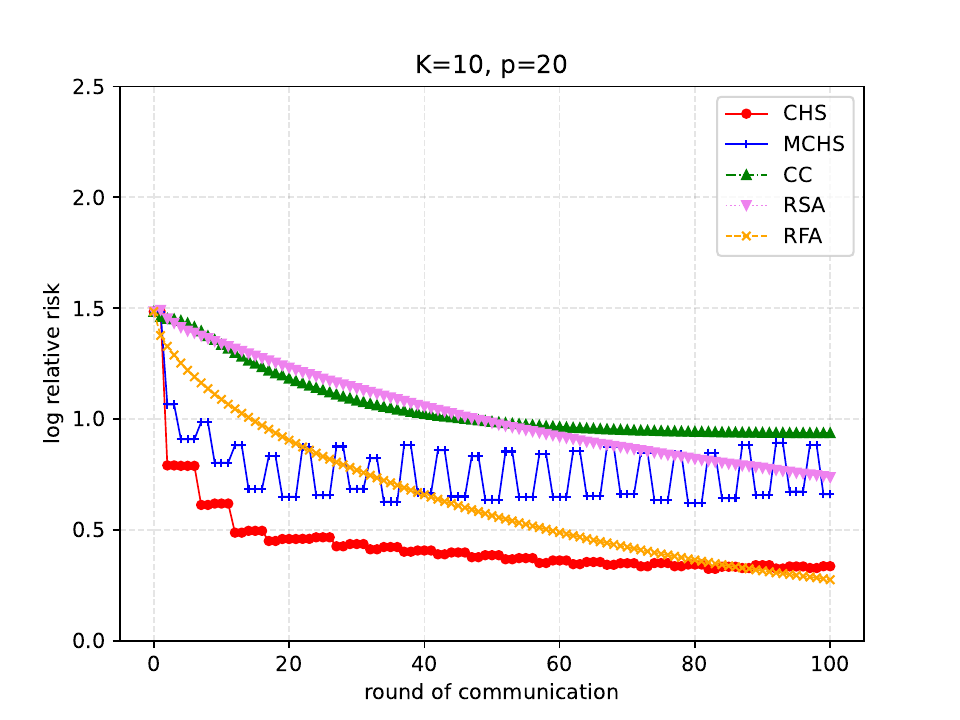}\hspace{.012\linewidth}%
  \includegraphics[trim=17bp 6bp 42bp 22bp,clip,width=.405\linewidth]{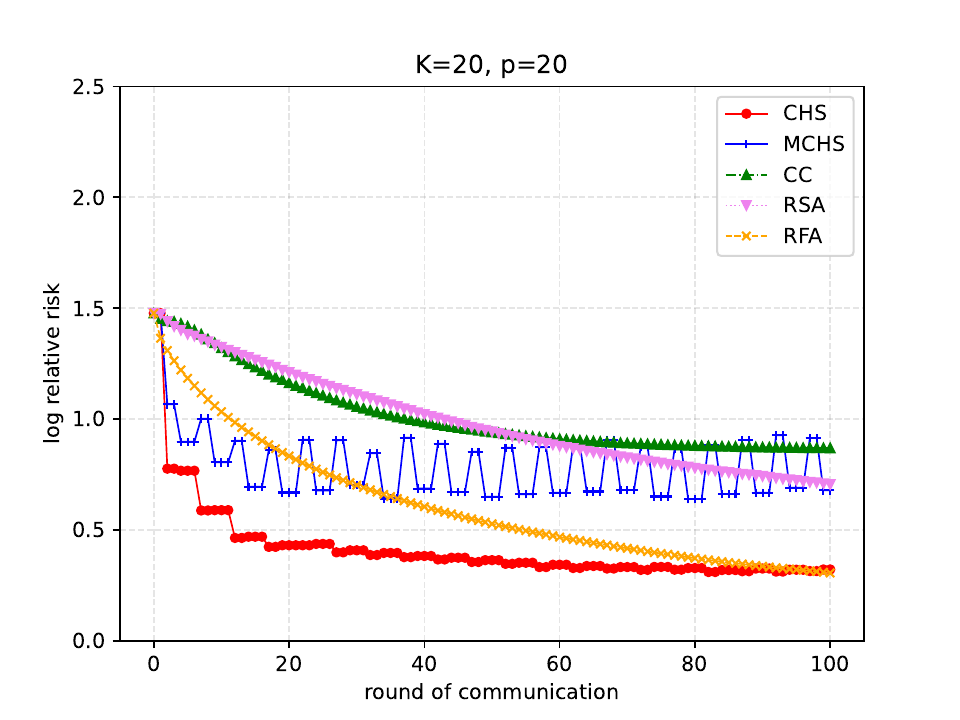}\par\vspace{3pt}
  \includegraphics[trim=17bp 6bp 42bp 22bp,clip,width=.405\linewidth]{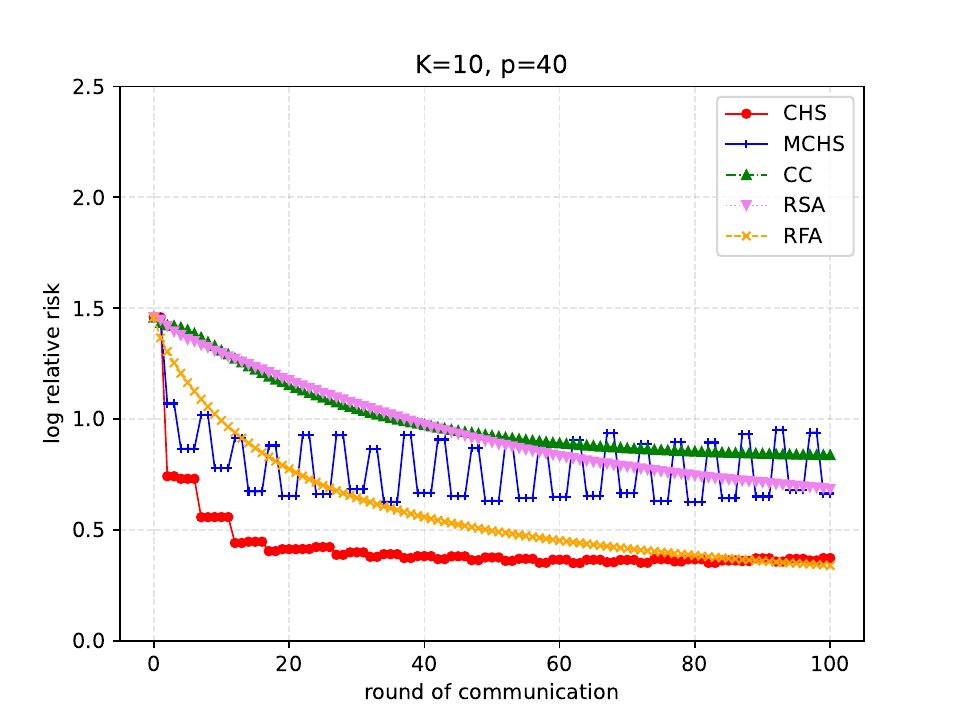}\hspace{.012\linewidth}%
  \includegraphics[trim=17bp 6bp 42bp 22bp,clip,width=.405\linewidth]{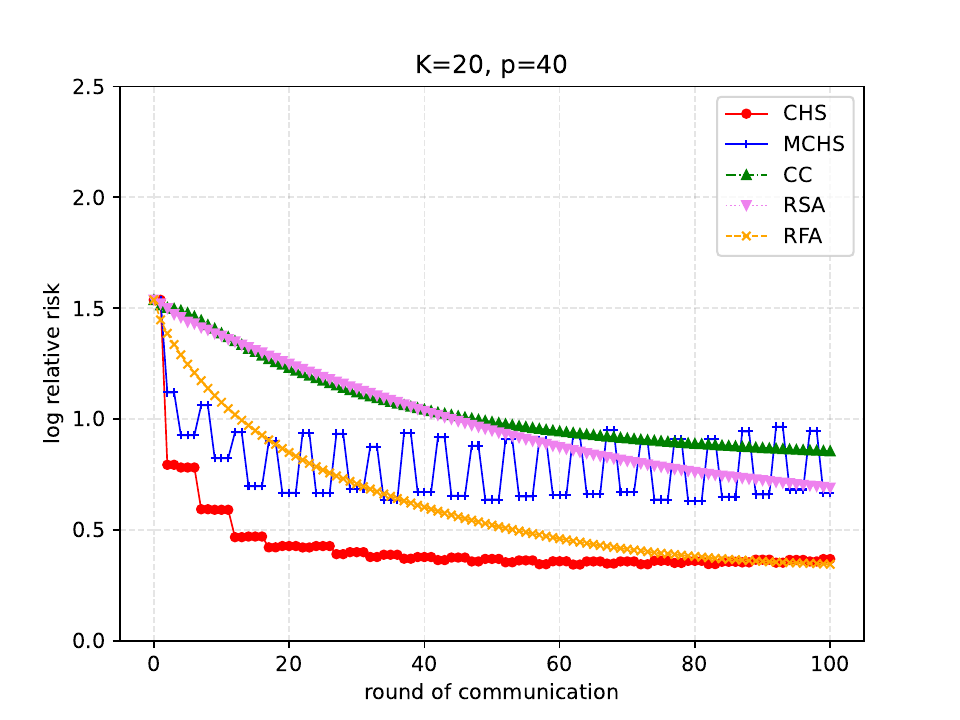}\par\vspace{3pt}
  \caption{The convergence process of logistic regression with a sign-flip attack, $\alpha=0.1$.}
  \label{fig_logistic_0.1_sign-flip}
\end{figure}

\begin{figure}[p]
  \centering
  \includegraphics[trim=17bp 6bp 42bp 22bp,clip,width=.405\linewidth]{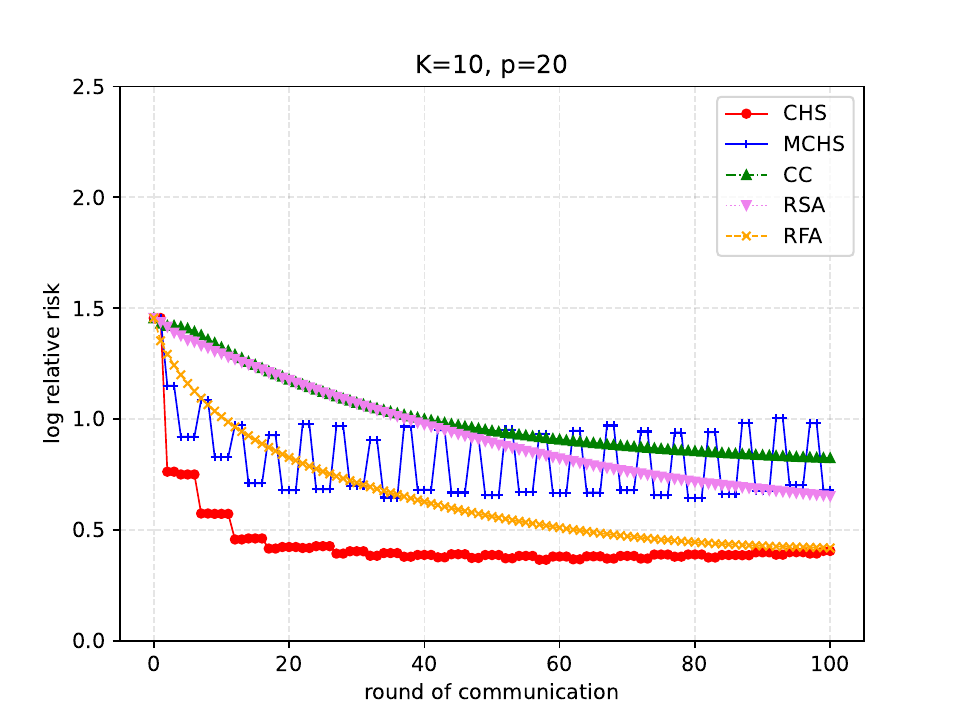}\hspace{.012\linewidth}%
  \includegraphics[trim=17bp 6bp 42bp 22bp,clip,width=.405\linewidth]{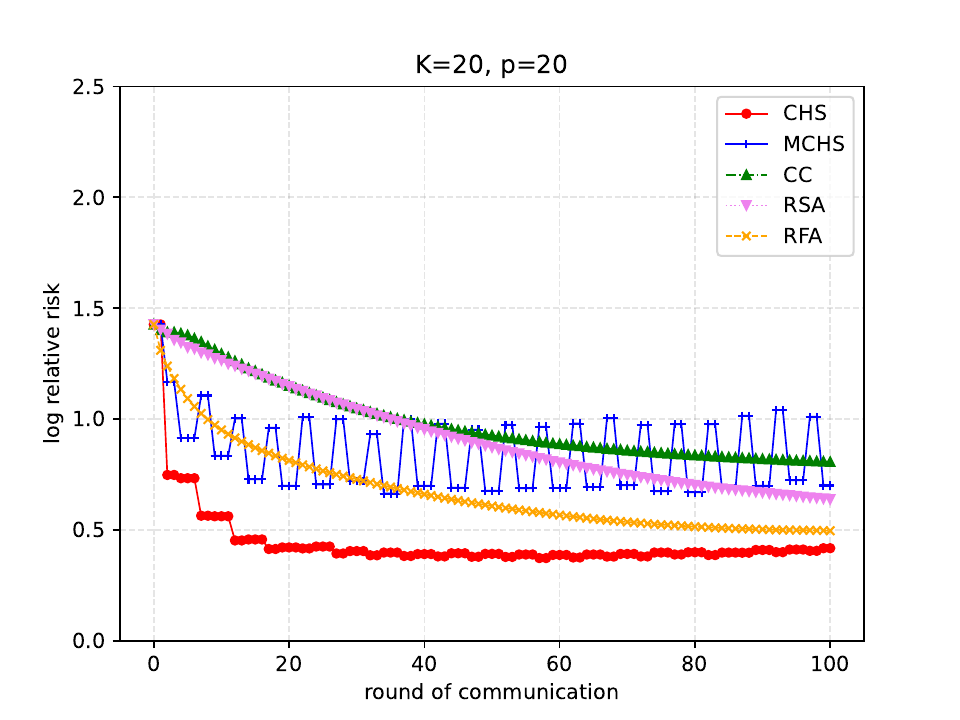}\par\vspace{3pt}
  \includegraphics[trim=17bp 6bp 42bp 22bp,clip,width=.405\linewidth]{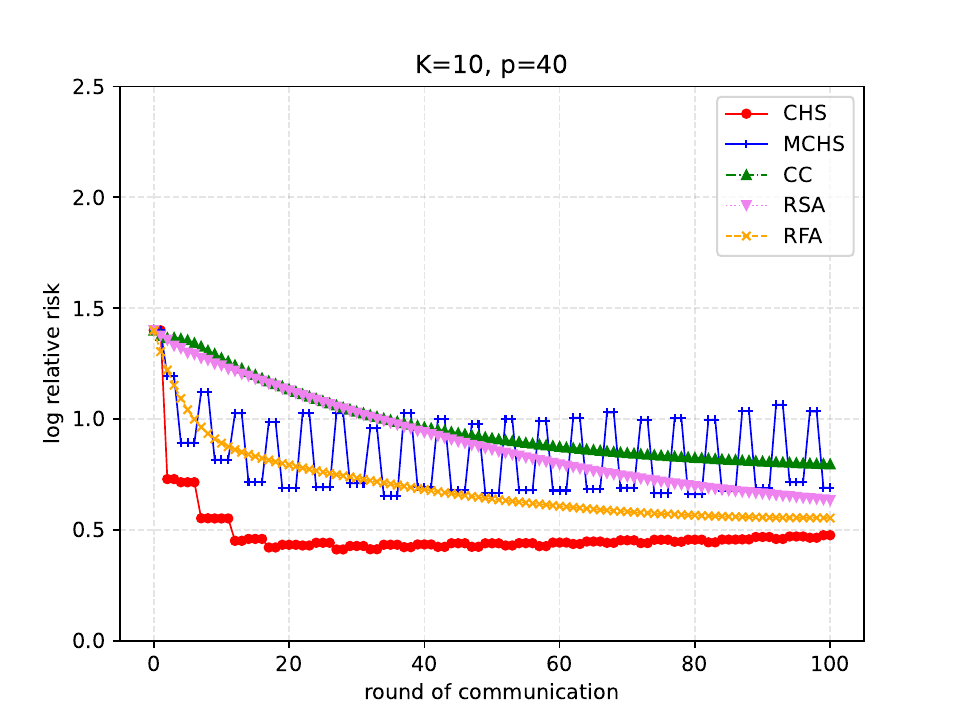}\hspace{.012\linewidth}%
  \includegraphics[trim=17bp 6bp 42bp 22bp,clip,width=.405\linewidth]{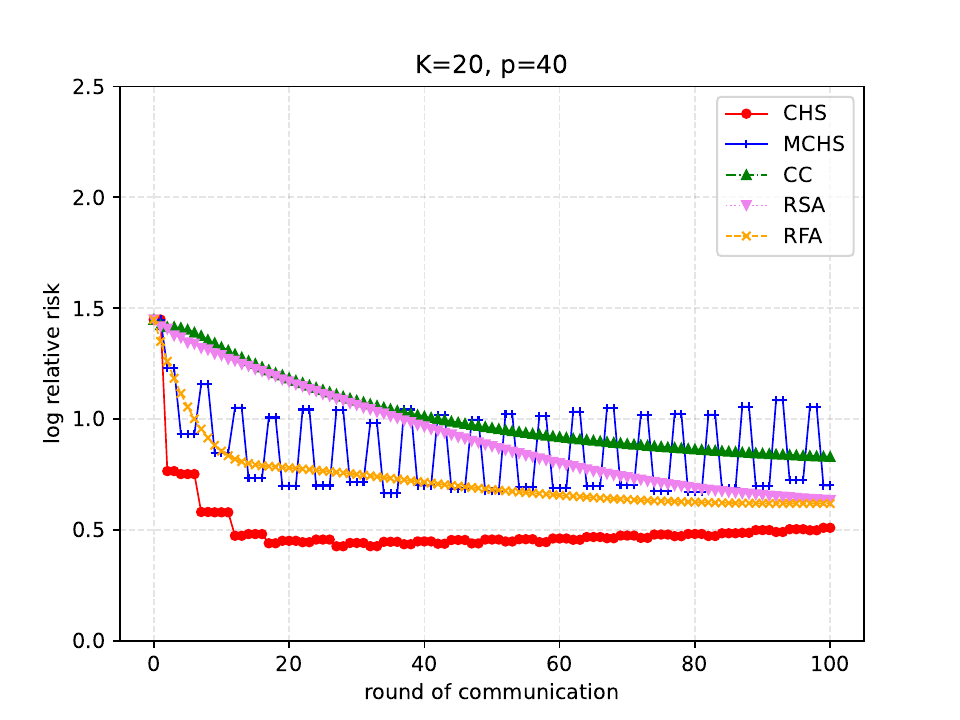}\par\vspace{3pt}
  \caption{The convergence process of logistic regression with a sign-flip attack, $\alpha=0.2$.}
  \label{fig_logistic_0.2_sign-flip}
\end{figure}

The specific settings are as follows: each worker generates its covariate from $N(\bmu_k,\bSigma_k), k\in[K]$ where $\mu_{kj}, j\in[p]$ are drawn independently from $U(-1,1)$. The entry of the covariance matrix is $\{\bSigma_k\}_{ij}=\rho_k^{|i-j|}$ where $\rho_k$ is sampled from $U(0.2,0.5)$ for each worker. Then, the response is generated according to ${\rm Bernoulli}\left(\frac{1}{1+e^{-\bx_i^\top\btheta^*}}\right)$ where $\btheta^*=(\frac{5}{1^{1/2}},\dots,\frac{5}{p^{1/2}})^\top$, with a total sample size of $N=20000$.
With respect to hyperparameter tuning, for CHS and MCHS, we use the outer iteration number $R=20$, the inner iteration number $T=2$, the scaling factor $\Gamma=10^4$, and the step size $\gamma=10$. For the CC algorithm, we use a backtrack strategy to find the stepsize hoping to ensure the fast convergence. That is, if the norm of the current gradient is larger than that at the last step, decay the step size by $\beta_t=0.9\beta_{t-1}$. Otherwise, keep the previous step size $\beta_t=\beta_{t-1}$. For the step size of RSA and RFA, we use a decay strategy $\beta_t = \beta_0 / \sqrt{t}$ suggested in \cite{li2019rsa}. Other parameters are found through grid search. The oracle loss value $\frac{1}{|\cH|}\sum_{k\in\cH}\cL_k(\btheta)$ is taken as the index to pick out the best hyperparameter in grid search. It should be emphasized that conducting such a grid search has two difficulties. One is that we cannot know in advance which workers are abnormal, i.e.~the set $\cB$ (or $\cH$) in practice. The other is that grid search often means multiple times of training on different combinations of hyperparameters, resulting in extra computation and communication cost. In contrast, CHS and MCHS have more convenient parameter tuning.
The coordinate-wise median aggregation of local estimates, $\widehat{\btheta}_0={\rm med}(\widehat{\btheta}_1,\dots,\widehat{\btheta}_K)$, $\widehat{\btheta}_k=\argmin_{\btheta\in\RR^d}\cL_k(\btheta)$, $k\in[K]$, is taken as the initial value.
The number of communication rounds is 100. Figures~\ref{fig_logistic_0}--\ref{fig_logistic_0.2_sign-flip} report the average results over 100 repetitions of each experiment.

As can be seen in Figure~\ref{fig_logistic_0}, the error of the initial estimate $\widehat{\btheta}_{\rm med}$ is increasing as $K$ and $p$ increase.
This basic fact confirms the poor scalability of $\widehat{\btheta}_{\rm med}$. Since there are no Byzantine workers, the CHS algorithm can converge to the same statistical accuracy as the global estimator while the MCHS algorithm preserves a non-vanishing bias due to the usage of median aggregation.
The CHS and MCHS algorithms have rapid convergence during the early iterations.
This is a benefit of the convex hull search from two aspects.
One is that it can efficiently solve the quadratic surrogate loss. That is, the solution of the CHS approximation $\widehat{\btheta}_{r,0}(\widehat{\bw})$ is an accurate approximation of the exact surrogate minimizer $\btheta_r^N$.
When $p$ increases while $K$ is unchanged, the acceleration in early iterations is enlarged due to the increase in the limit on the number of candidates $\sqrt{d}$.
The other has been demonstrated in Figure \ref{fig:chs_illustrate}: search in a convex hull allows us to use a more progressive step size and this large step size is fixed during all the iterations with no decay to accelerate each iteration as much as possible.
Figures~\ref{fig_logistic_0.1_gaussian} and \ref{fig_logistic_0.2_gaussian} present the convergence results under Gaussian contamination.
Under Gaussian contamination, all algorithms cannot converge to the same statistical accuracy as the global estimator. This bias grows larger as $K$, $d$, and $\alpha$ increase.
As for speed, CHS and MCHS still enjoy a considerable acceleration in early steps.
In Figure~\ref{fig_logistic_0.2_gaussian}, as the contamination level increases, increasing $p$ cannot bring more acceleration in early steps as it does for $\alpha=0$ or $0.1$.
Figures~\ref{fig_logistic_0.1_sign-flip} and \ref{fig_logistic_0.2_sign-flip} present the convergence results under sign-flip contamination.
In sign-flip contamination, the scaling factor has lost its effect. Therefore, the robustness of CHS has been weakened.
MCHS can still maintain its robustness by its double median aggregation when the scaling factor lapses.
This is clear when 100 rounds are run in Figure~\ref{fig_logistic_0.2_gaussian} and Figure~\ref{fig_logistic_0.2_sign-flip}.
The gap between CHS and MCHS is narrowed from Gaussian to sign-flip attacks.

\FloatBarrier

\medskip

\noindent{\textbf{Example 2. LAD regression (non-smooth and convex)}}
LAD regression, also called $\ell_1$ regression or median regression, minimizes the sum of absolute residuals:
\begin{gather*}
\cL(\btheta) = \frac{1}{n}\sum_{i=1}^n|y_i - \bx_i^\top\btheta|.
\end{gather*}
It's a commonly used regression method that is robust to individual outlier data points. In a federated environment, outlier points are usually present due to the large total sample size $N$ and have an exaggerated effect on the local estimate because $n$ is small. Denote $r_i(\btheta)=y_i-\bx_i^\top\btheta$ as the residual on the $i$th data point. The absolute value $|r|$ is not differentiable at $r=0$. We therefore introduce a smooth approximation: the log-sum-exp (LSE) loss, which has the form:
\begin{gather*}
\cL_{\rm LSE}(\btheta)=\frac{1}{n}\sum_{i=1}^n\lambda\log\left(e^{\frac{r_i(\btheta)}{\lambda}}+e^{\frac{-r_i(\btheta)}{\lambda}}\right),
\end{gather*}
where $\phi_\lambda(r)=\lambda\log(e^{\frac{r}{\lambda}}+e^{\frac{-r}{\lambda}}), \lambda>0$ is a smooth approximation of $|r|$ and they get closer as $\lambda$ tends to zero. It has the gradient and Hessian
\begin{gather*}
\nabla\cL_{\rm LSE}(\btheta)=-\frac{1}{n}\bX^\top\tanh\left(\frac{\br(\btheta)}{\lambda}\right),~\br(\btheta)=\by-\bX\btheta, \\
\nabla^2\cL_{\rm LSE}(\btheta)=\frac{1}{n\lambda}\bX^\top{\rm diag}\left(1-\tanh^2\left(\frac{\br(\btheta)}{\lambda}\right)\right)\bX,
\end{gather*}
where the $\tanh$ function acts on the input residual vector entry-wise.
After transfer to the LSE loss, we can conduct a Taylor expansion and use the gradient and Hessian to
construct a least-squares type surrogate as stated in Section 2.2.1.

\begin{figure}[H]
  \centering
  \includegraphics[trim=17bp 6bp 42bp 22bp,clip,width=.405\linewidth]{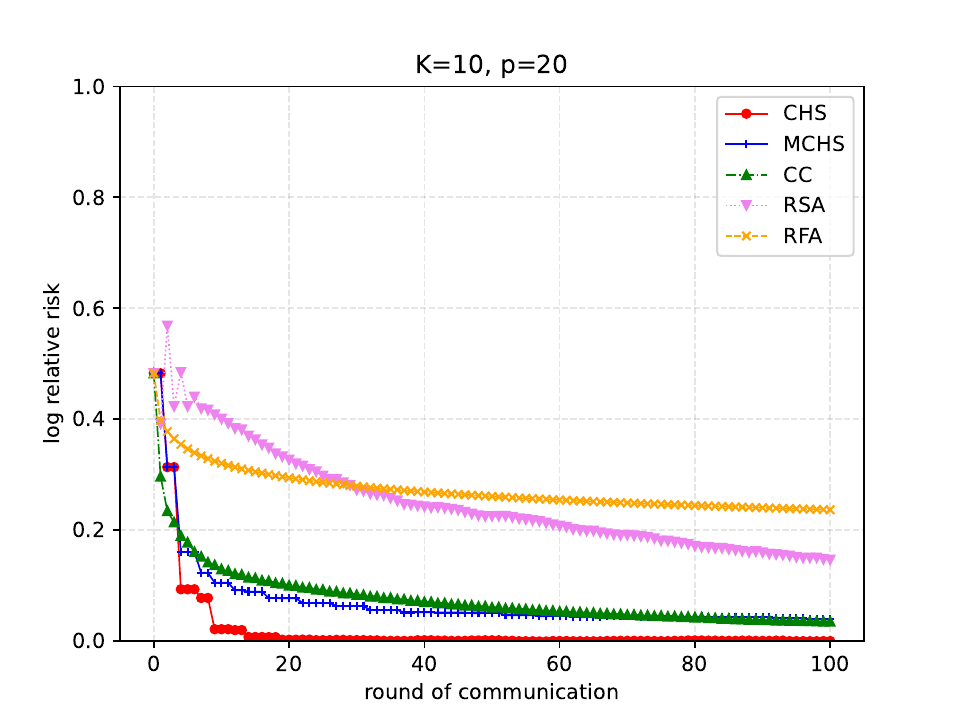}\hspace{.012\linewidth}%
  \includegraphics[trim=17bp 6bp 42bp 22bp,clip,width=.405\linewidth]{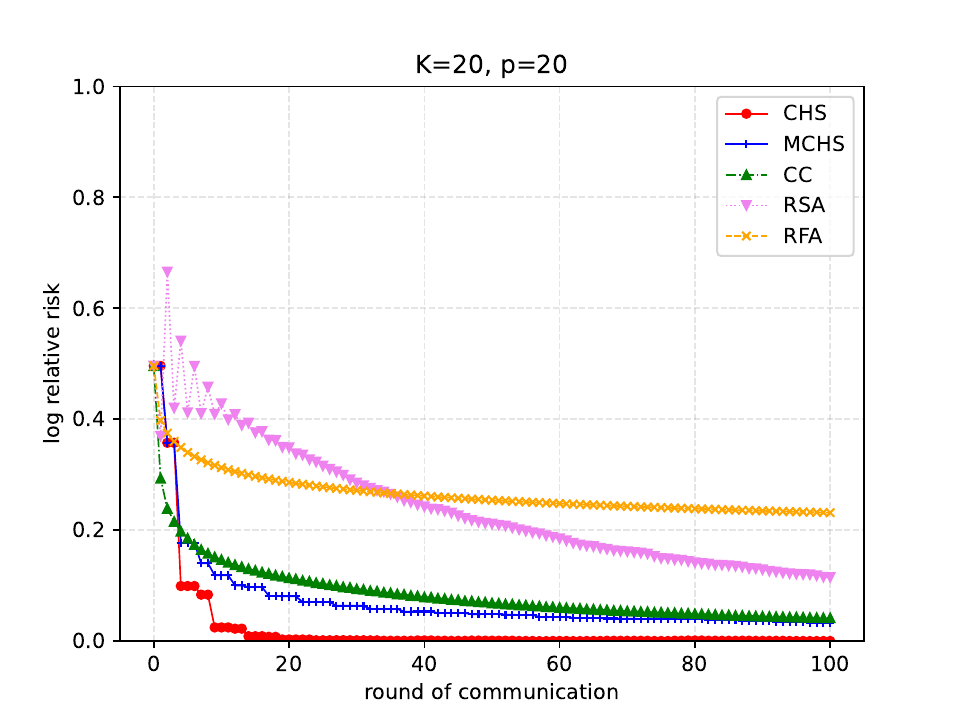}\par\vspace{3pt}
  \includegraphics[trim=17bp 6bp 42bp 22bp,clip,width=.405\linewidth]{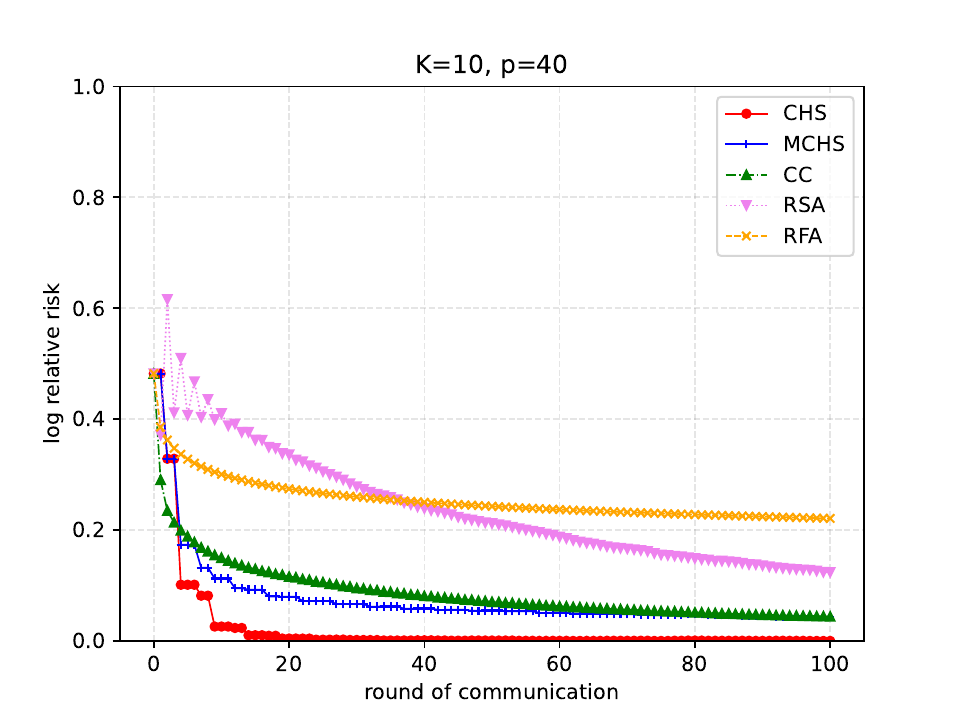}\hspace{.012\linewidth}%
  \includegraphics[trim=17bp 6bp 42bp 22bp,clip,width=.405\linewidth]{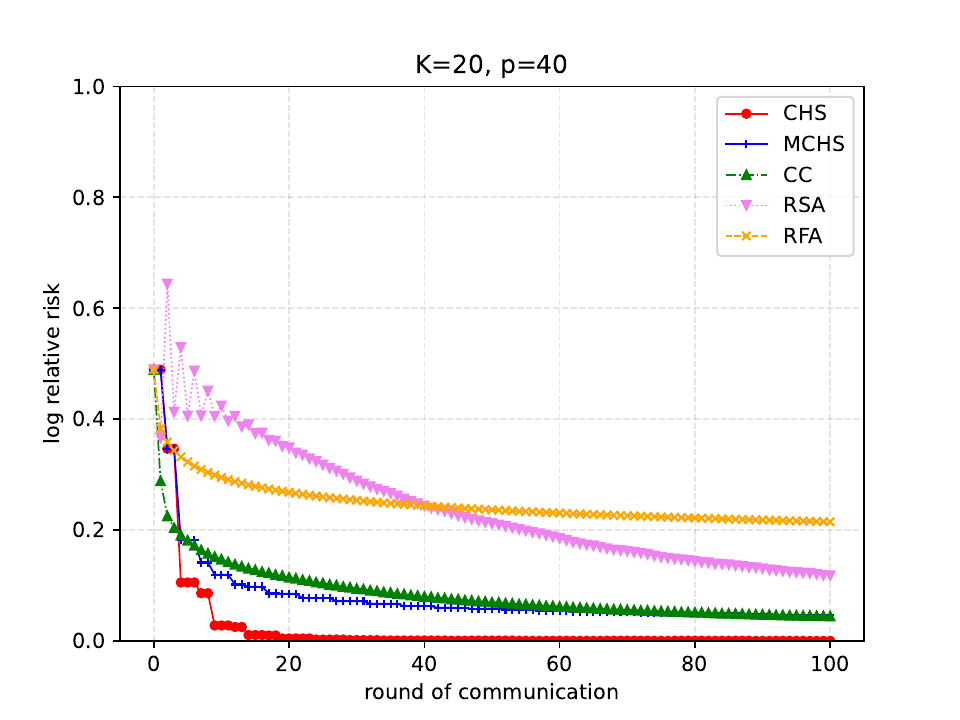}\par\vspace{3pt}
  \caption{The convergence process of LAD regression with no Byzantine device.}
  \label{fig_LAD_0}
\end{figure}

\begin{figure}[p]
  \centering
  \includegraphics[trim=17bp 6bp 42bp 22bp,clip,width=.405\linewidth]{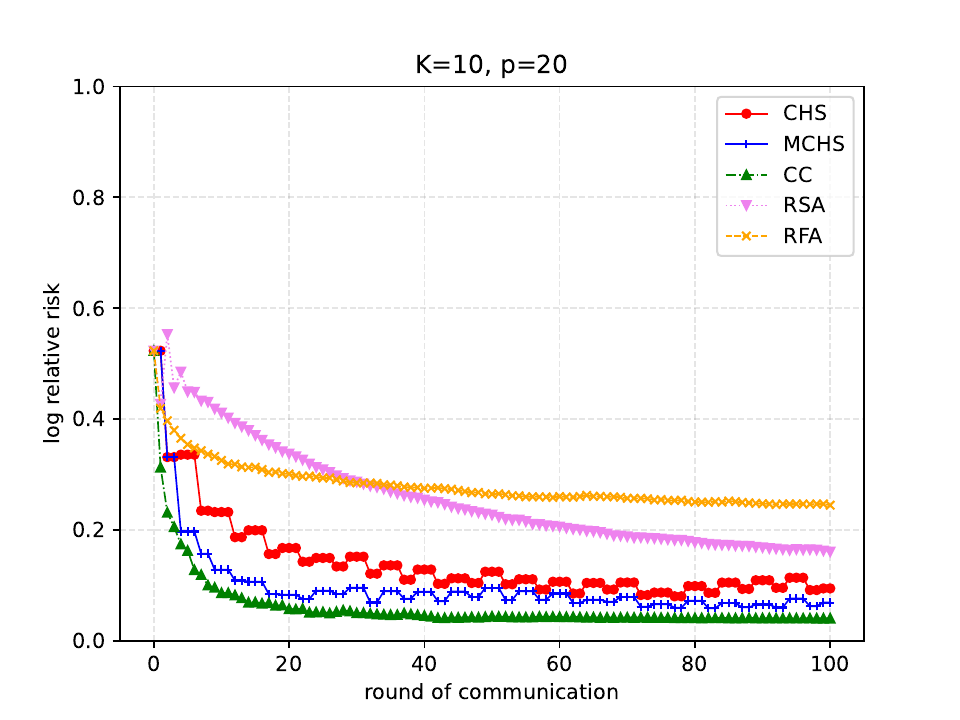}\hspace{.012\linewidth}%
  \includegraphics[trim=17bp 6bp 42bp 22bp,clip,width=.405\linewidth]{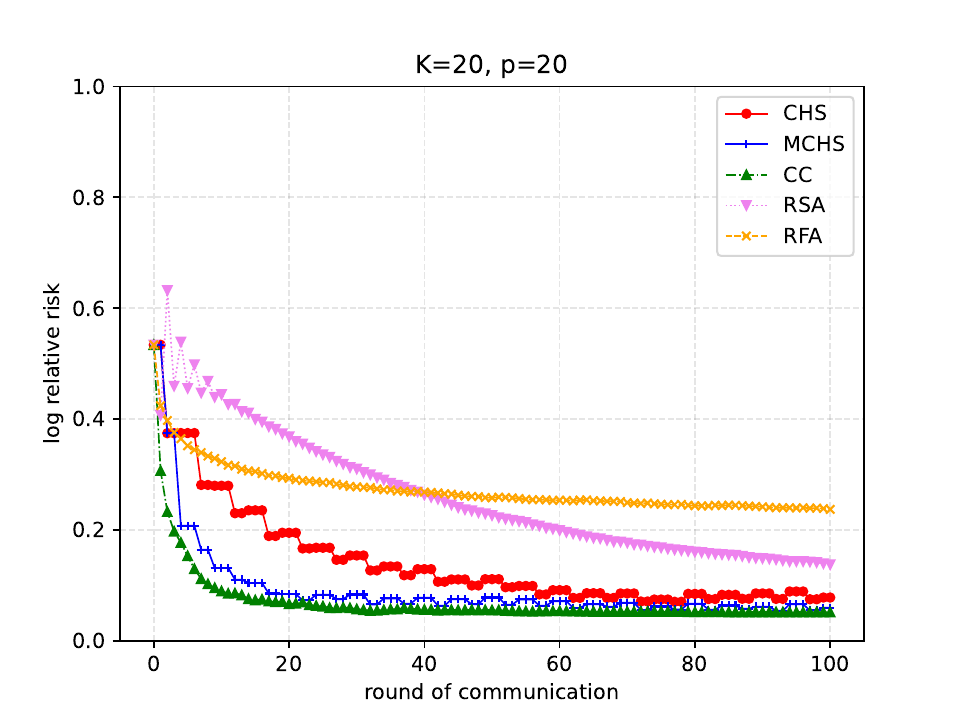}\par\vspace{3pt}
  \includegraphics[trim=17bp 6bp 42bp 22bp,clip,width=.405\linewidth]{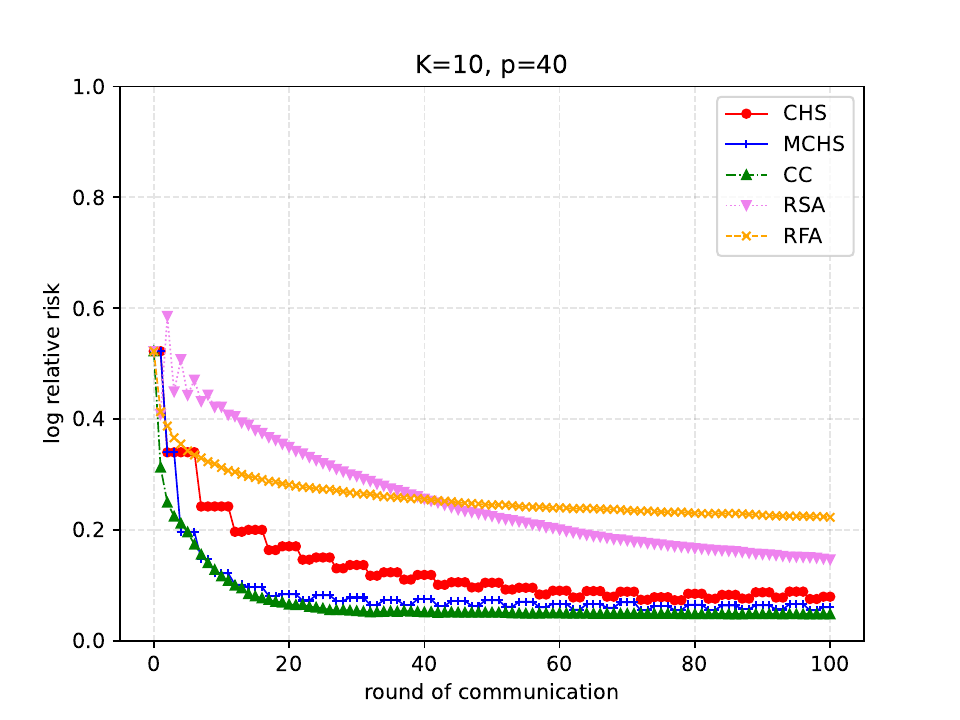}\hspace{.012\linewidth}%
  \includegraphics[trim=17bp 6bp 42bp 22bp,clip,width=.405\linewidth]{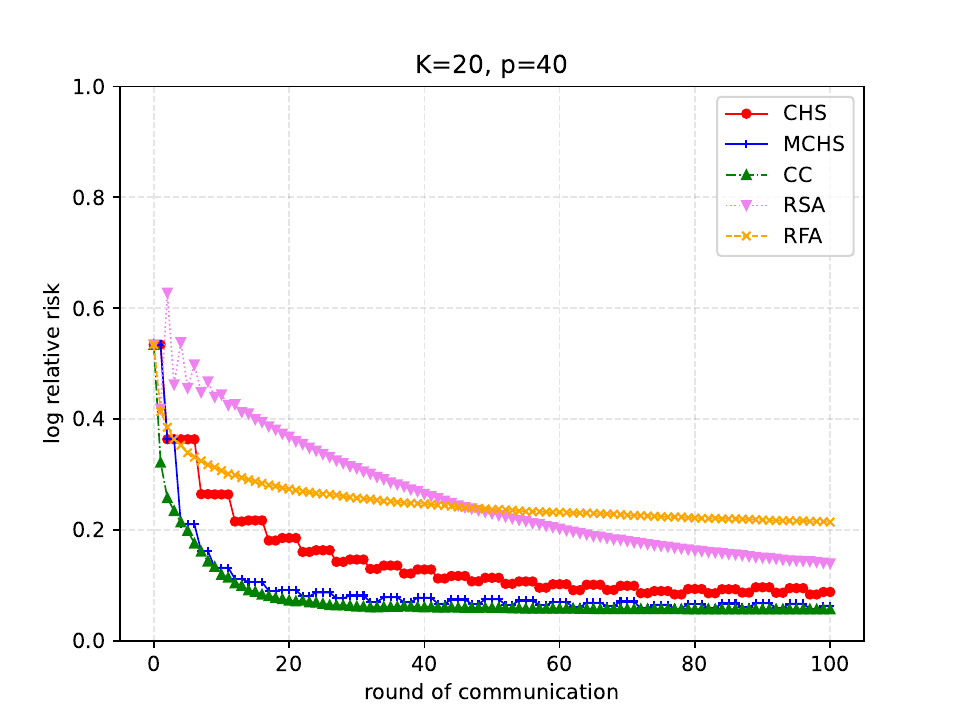}\par\vspace{3pt}
  \caption{The convergence process of LAD regression with a Gaussian attack, $\alpha=0.1$.}
  \label{fig_LAD_0.1_gaussian}
\end{figure}

\begin{figure}[p]
  \centering
  \includegraphics[trim=17bp 6bp 42bp 22bp,clip,width=.405\linewidth]{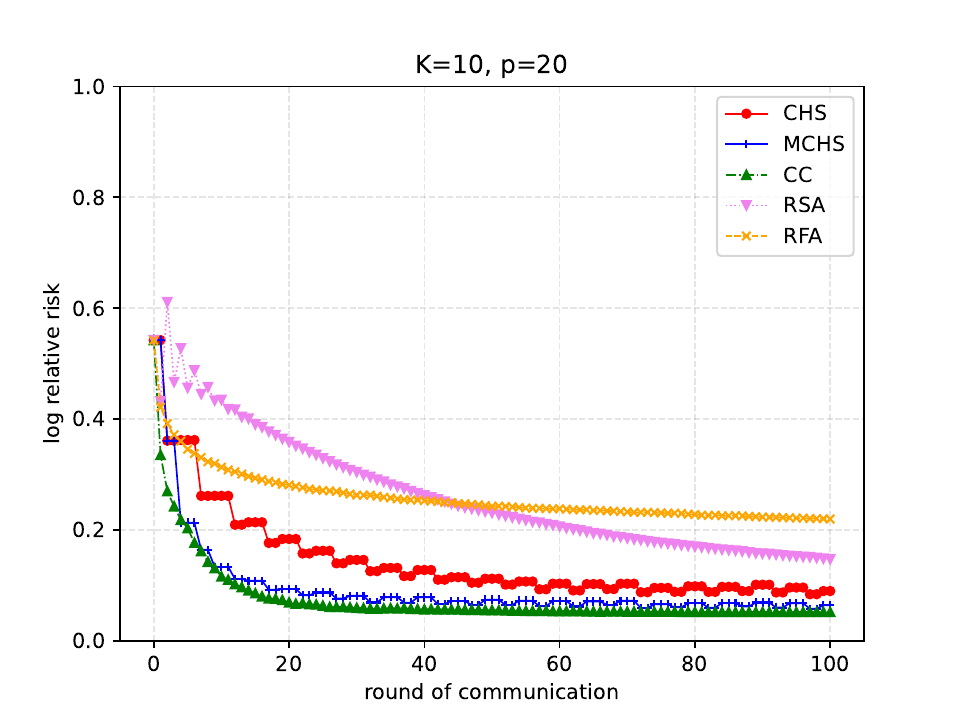}\hspace{.012\linewidth}%
  \includegraphics[trim=17bp 6bp 42bp 22bp,clip,width=.405\linewidth]{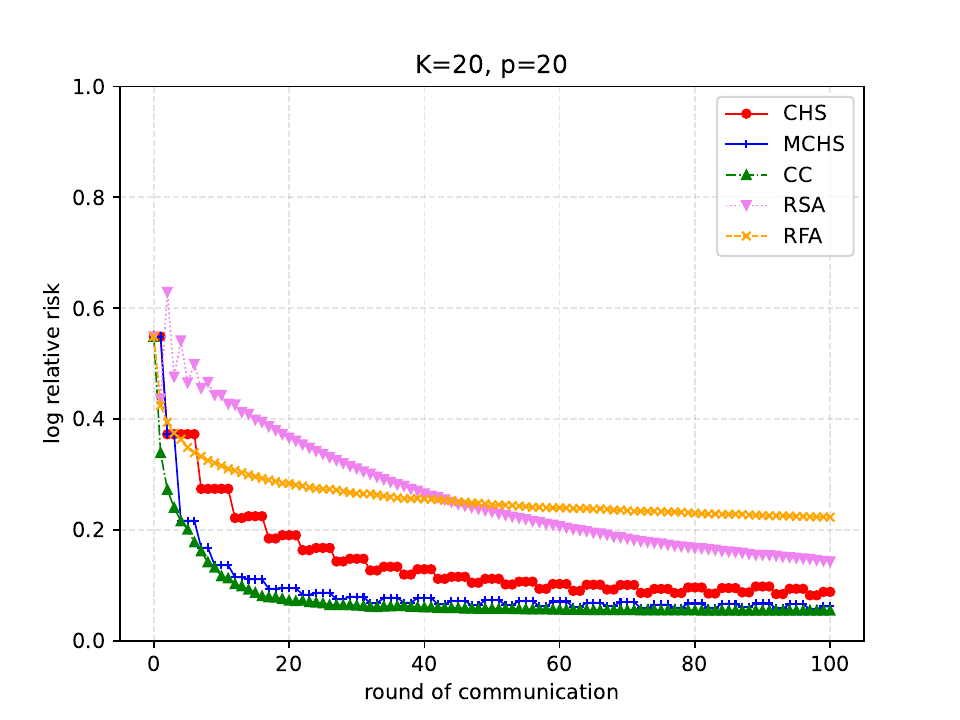}\par\vspace{3pt}
  \includegraphics[trim=17bp 6bp 42bp 22bp,clip,width=.405\linewidth]{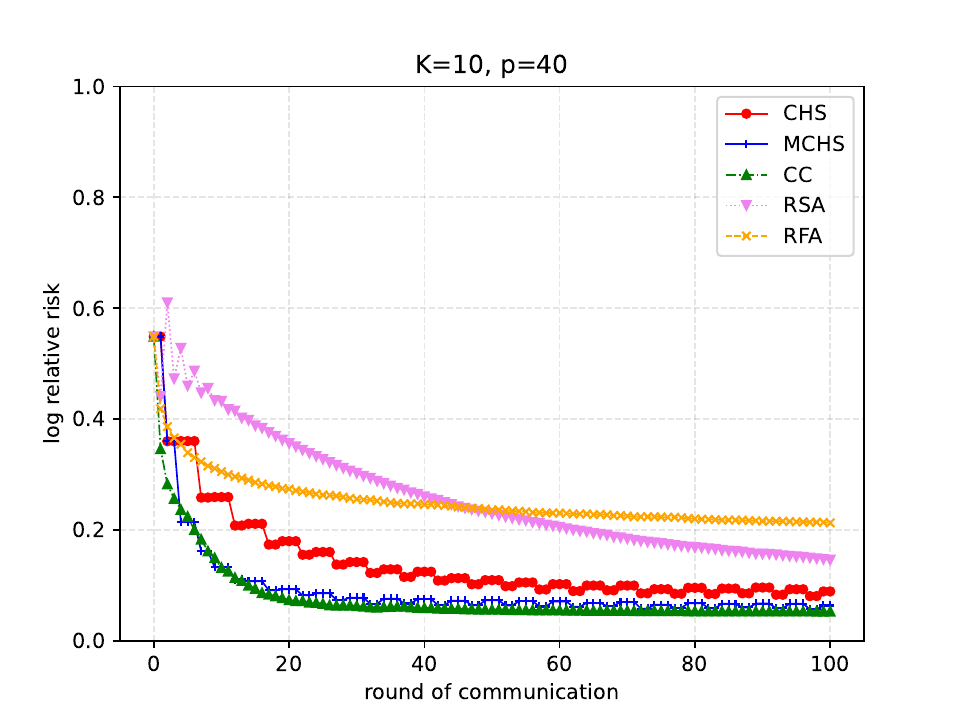}\hspace{.012\linewidth}%
  \includegraphics[trim=17bp 6bp 42bp 22bp,clip,width=.405\linewidth]{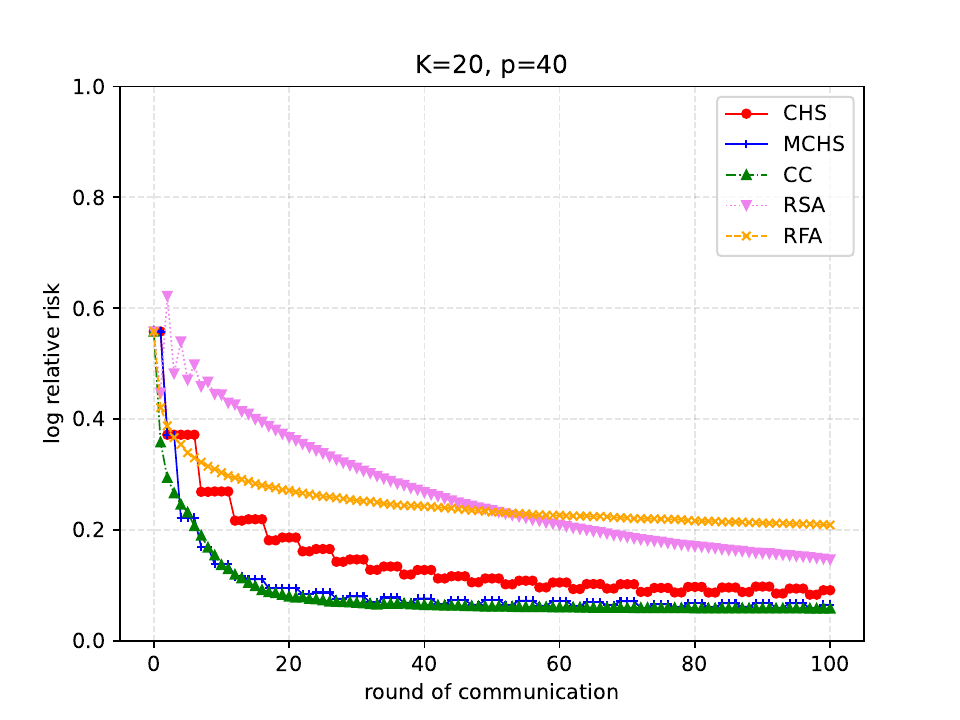}\par\vspace{3pt}
  \caption{The convergence process of LAD regression with a Gaussian attack, $\alpha=0.2$.}
  \label{fig_LAD_0.2_gaussian}
\end{figure}

\begin{figure}[p]
  \centering
  \includegraphics[trim=17bp 6bp 42bp 22bp,clip,width=.405\linewidth]{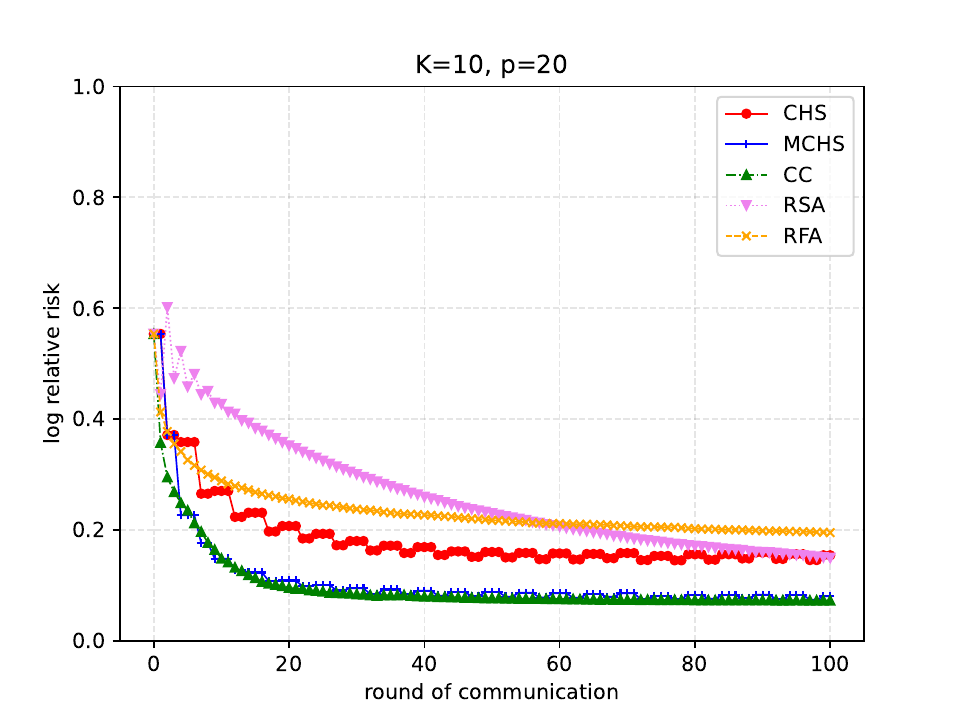}\hspace{.012\linewidth}%
  \includegraphics[trim=17bp 6bp 42bp 22bp,clip,width=.405\linewidth]{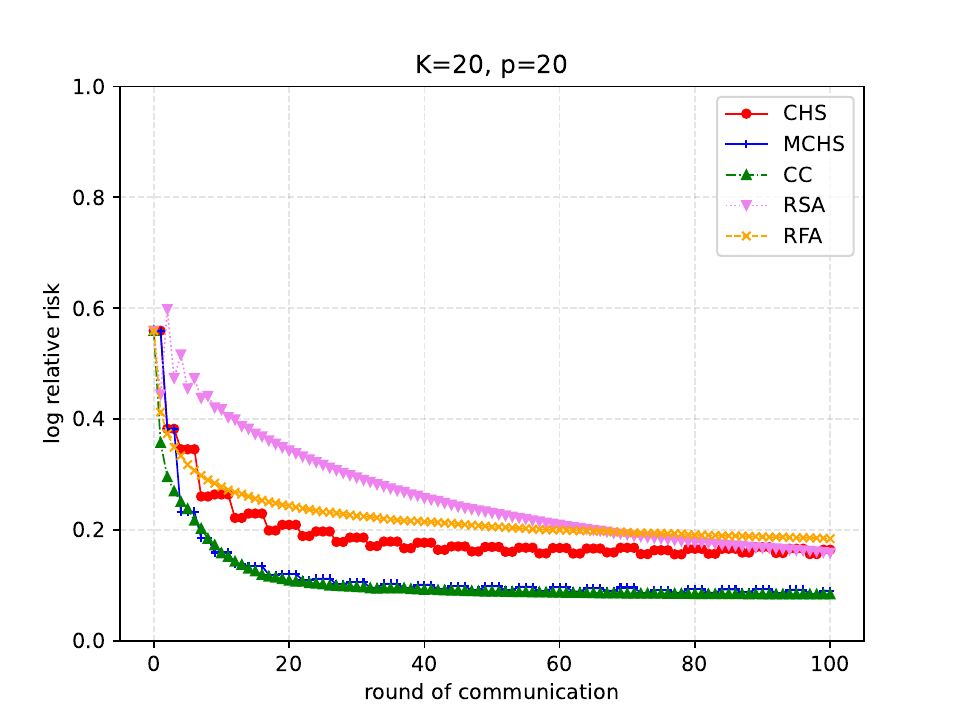}\par\vspace{3pt}
  \includegraphics[trim=17bp 6bp 42bp 22bp,clip,width=.405\linewidth]{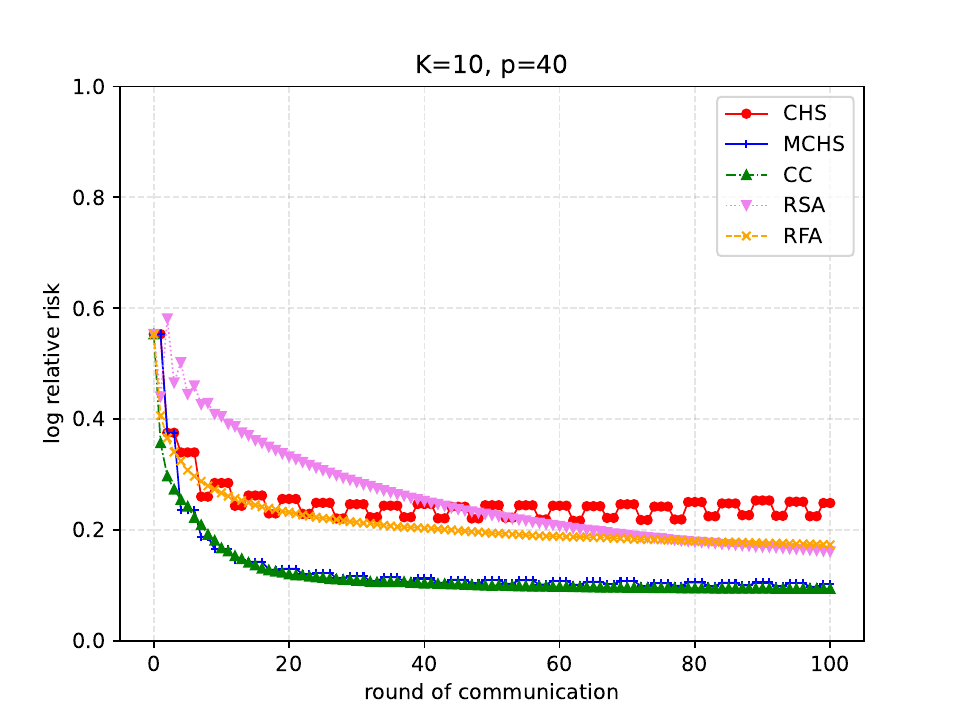}\hspace{.012\linewidth}%
  \includegraphics[trim=17bp 6bp 42bp 22bp,clip,width=.405\linewidth]{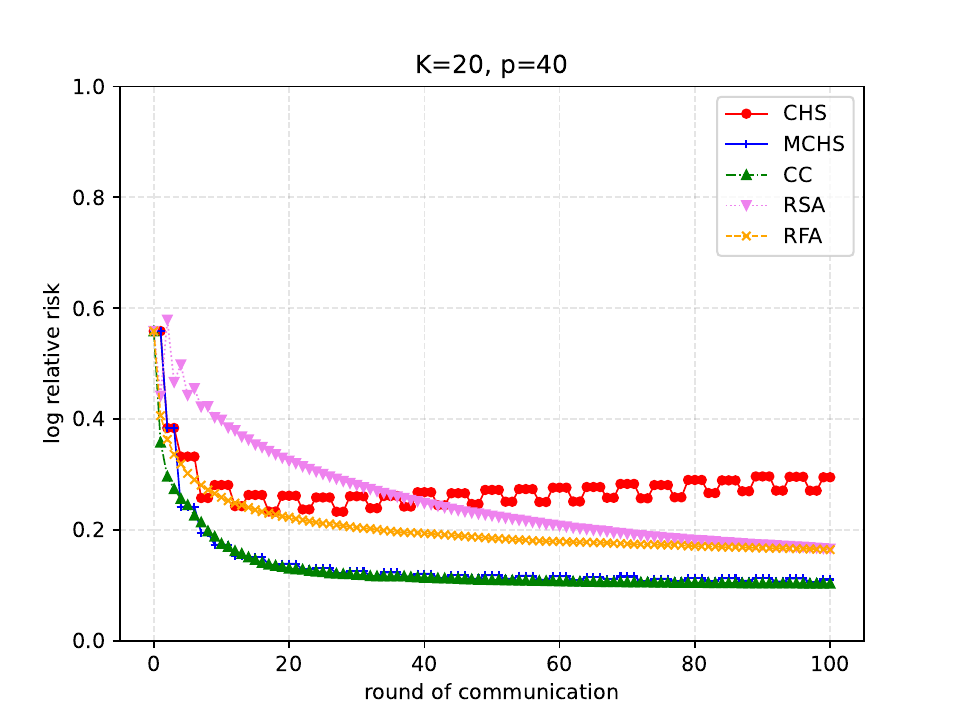}\par\vspace{3pt}
  \caption{The convergence process of LAD regression with a sign-flip attack, $\alpha=0.1$.}
  \label{fig_LAD_0.1_sign-flip}
\end{figure}

\begin{figure}[p]
  \centering
  \includegraphics[trim=17bp 6bp 42bp 22bp,clip,width=.405\linewidth]{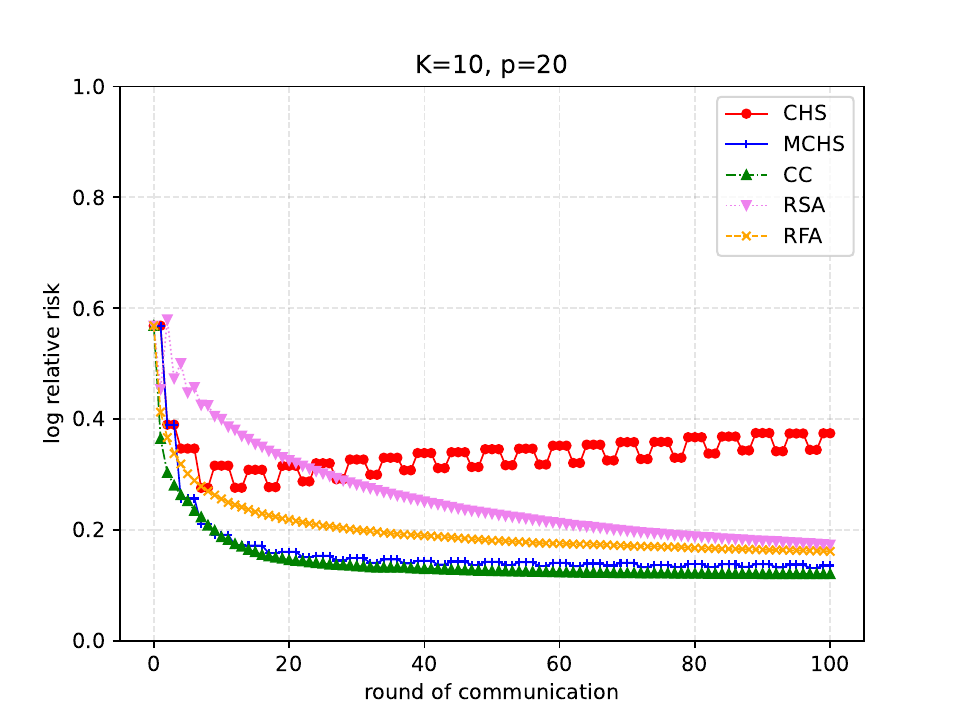}\hspace{.012\linewidth}%
  \includegraphics[trim=17bp 6bp 42bp 22bp,clip,width=.405\linewidth]{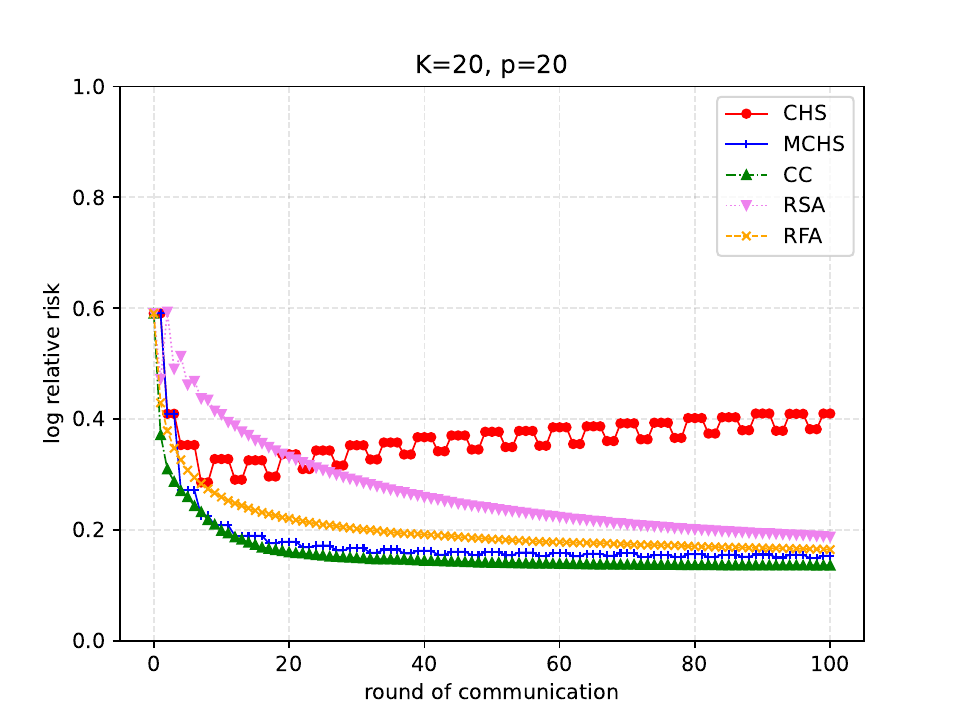}\par\vspace{3pt}
  \includegraphics[trim=17bp 6bp 42bp 22bp,clip,width=.405\linewidth]{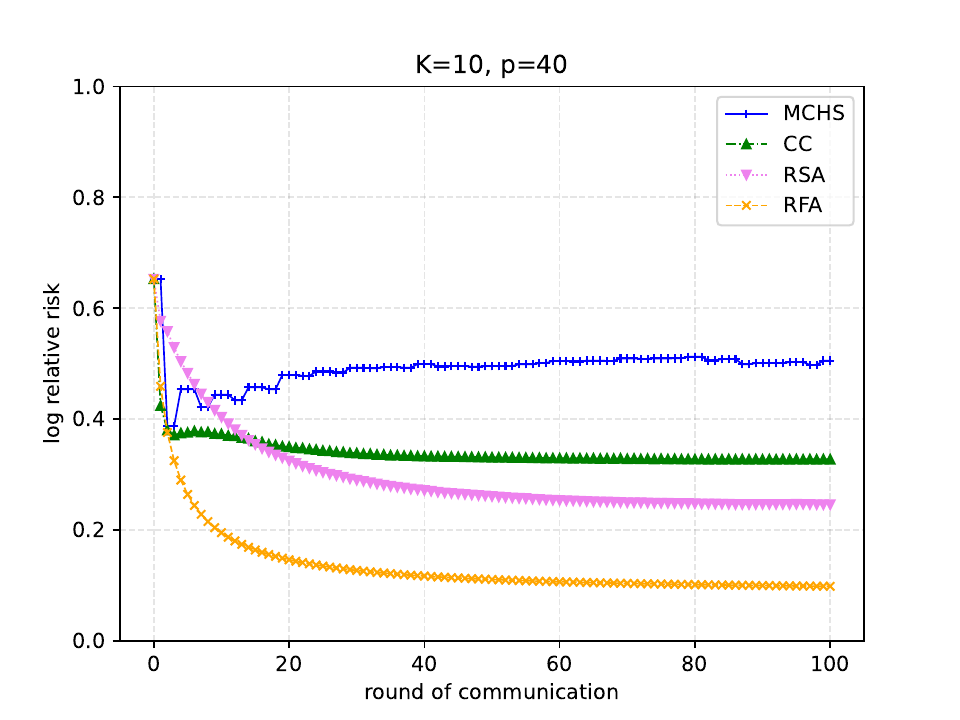}\hspace{.012\linewidth}%
  \includegraphics[trim=17bp 6bp 42bp 22bp,clip,width=.405\linewidth]{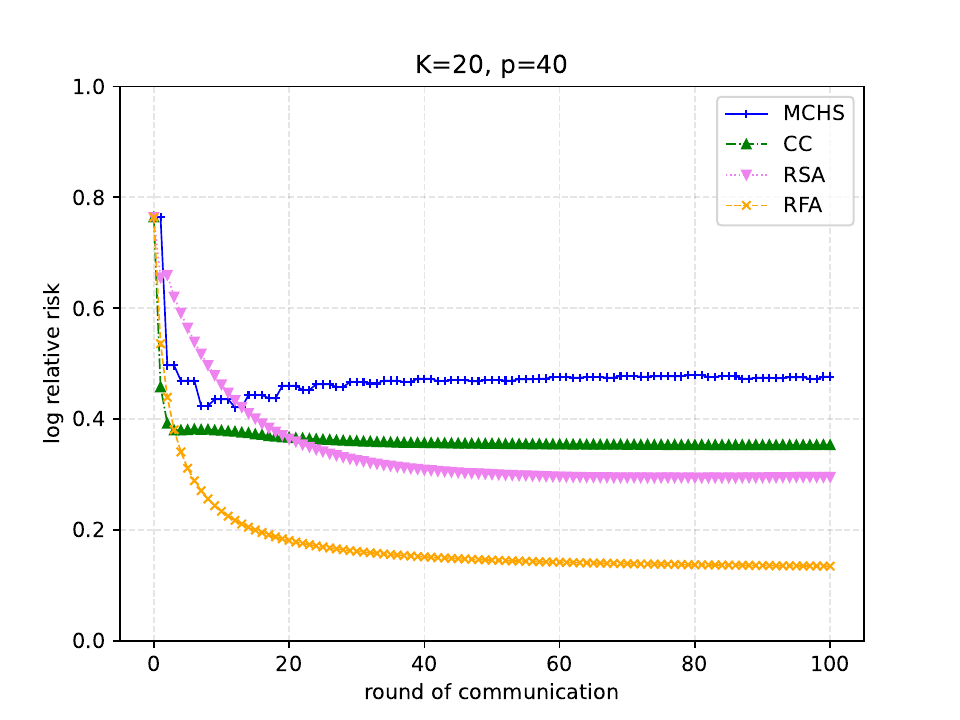}\par\vspace{3pt}
  \caption{The convergence process of LAD regression with a sign-flip attack, $\alpha=0.2$.}
  \label{fig_LAD_0.2_sign-flip}
\end{figure}

The specific settings are as follows: the true parameter and covariate are generated as in Example 1. Each worker then generates $90\%$ of its random noise from $N(0,1)$ and $10\%$ from ${\rm Cauchy}(0, 1)$.
The response is obtained through a linear relationship: $y=\bx^\top\btheta+\varepsilon$ with a total sample size of $N=10000$.
Log relative risk here is replaced using $\log\left(\frac{\|\widehat{\btheta}-\btheta^*\|}{\|\widehat{\btheta}_{\rm LSE}-\btheta^*\|}\right)$ where $\widehat{\btheta}_{\rm LSE}$ is the parameter estimated by the LSE loss. Other settings are the same as in Example 1. Figures~\ref{fig_LAD_0}--\ref{fig_LAD_0.2_sign-flip} show the results.

As Figure~\ref{fig_LAD_0} shows, we again observe that CHS can converge to the zero log relative risk, which means the same statistical accuracy as $\widehat{\btheta}_{\rm LSE}$ while MCHS has a substantial bias.
As for convergence speed, CHS achieves the fastest convergence with only 20 rounds of communication to converge. MCHS, CC and RFA are on a par, taking 60 rounds of communication.
RSA converges the slowest but is more accurate than RFA.
Note that CHS and MCHS still enjoy remarkable acceleration during the early iterations.
In the context of federated learning, it's convenient to find a close initial value by using some simple aggregation rule such as the coordinate-wise median. Therefore, solving the second-order surrogate loss produced by Taylor expansion is exactly Newton's method and possesses
quadratic convergence.
However, it should be emphasized that this is based on the fact that an effective smooth approximation of the original loss can be found, as in this example: the log-sum-exp approximation to the original absolute value loss.
From Figures~\ref{fig_LAD_0.1_gaussian} and \ref{fig_LAD_0.2_gaussian}, MCHS and CC have very similar performance in both speed and bias in all $K, p, \alpha$ while CHS has a slightly larger bias and slower convergence.
Figures~\ref{fig_LAD_0.1_sign-flip} and \ref{fig_LAD_0.2_sign-flip} display the results of sign-flip contamination.
In sign-flip contamination, as we also observed in logistic regression, MCHS is more robust than CHS.
When $\alpha=0.1, p=40$ and $\alpha=0.2, p=20$, CHS shows a divergent trend while MCHS still converges stably and has performance very close to that of CC in terms of speed and accuracy.
However, we emphasize again that CC achieves this performance with more cumbersome hyperparameter tuning while MCHS does not.
When $\alpha=0.2, p=40$, CHS breaks down on the weight optimization due to the squared prediction error matrix no longer being positive semi-definite.
MCHS can still work but also shows a divergent trend.
The RFA achieves the best result in this case due to its superiority in robustness brought by geometric median aggregation.

\FloatBarrier

\subsection{Confidence interval}\label{sec:intervals}
\begin{figure}[!htbp]
  \centering\setstretch{1}
  \begin{subfigure}{.5\textwidth}
        \includegraphics[trim=17bp 6bp 42bp 22bp,clip,width=.992\linewidth]{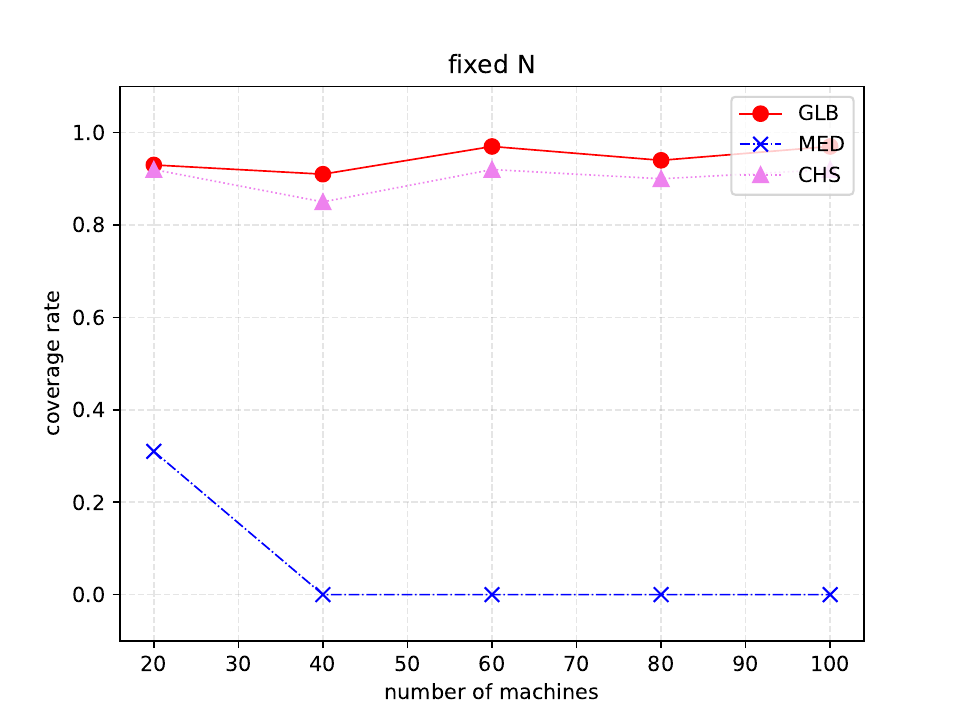}
  \end{subfigure}%
  \begin{subfigure}{.5\textwidth}
        \includegraphics[trim=17bp 6bp 42bp 22bp,clip,width=.992\linewidth]{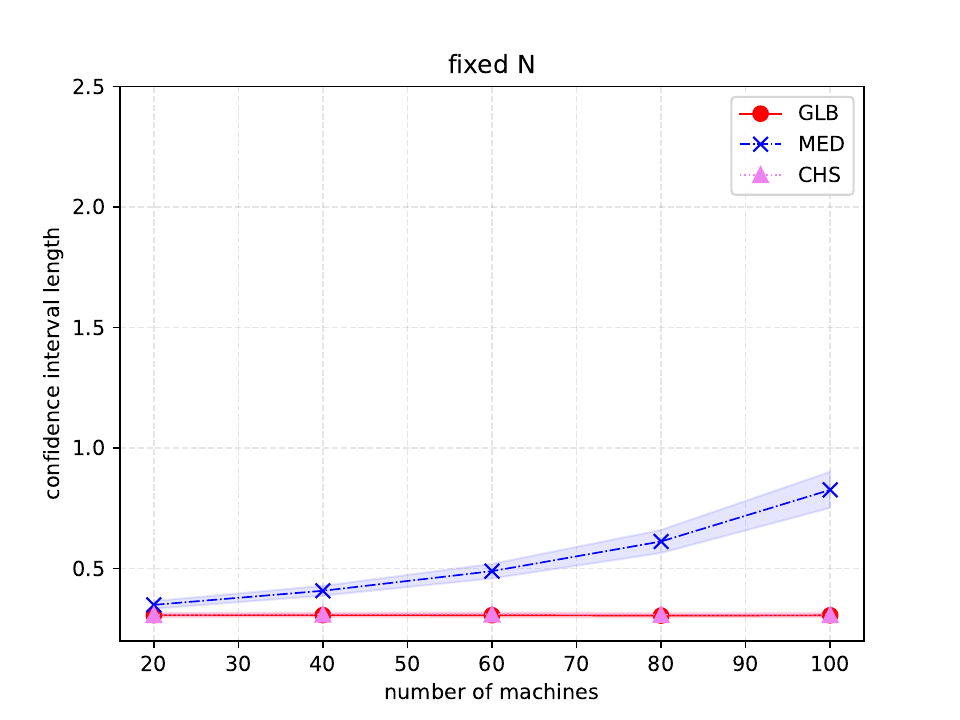}
  \end{subfigure}\par
  \begin{subfigure}{.5\textwidth}
        \includegraphics[trim=17bp 6bp 42bp 22bp,clip,width=.992\linewidth]{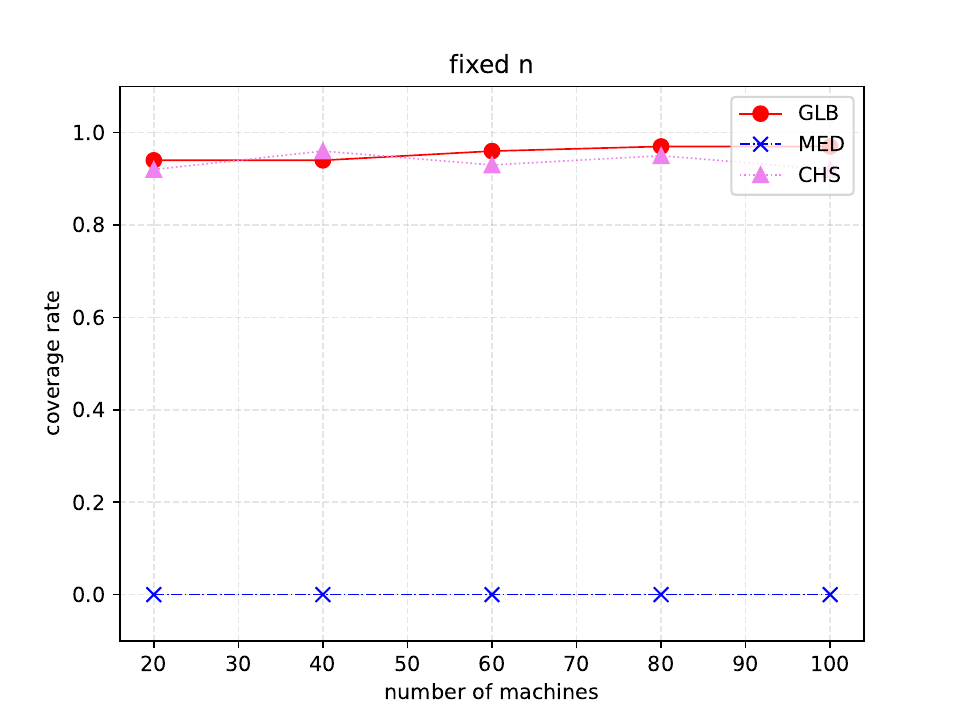}
  \end{subfigure}%
  \begin{subfigure}{.5\textwidth}
        \includegraphics[trim=17bp 6bp 42bp 22bp,clip,width=.992\linewidth]{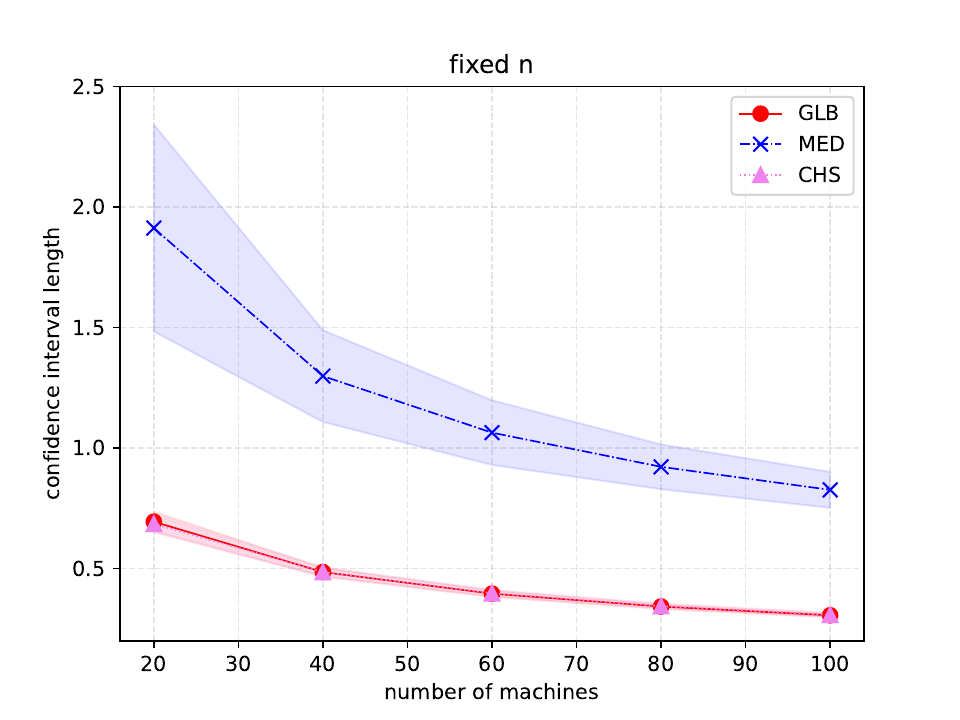}
  \end{subfigure}
  \caption{Coverage rate and length of asymptotic confidence intervals constructed by different estimators. MED, GLB, and CHS display the confidence intervals constructed by $\widehat{\btheta}_{\rm MED}$, $\widehat{\btheta}_N$ and $\widehat{\btheta}_{\rm CHS}$ respectively. The first row fixes the total sample size $N=50000$ and changes $K$. The second row fixes the local sample size $n=500$ and changes $K$. The shaded area represents the standard deviation from 100 repetitions.}
  \label{fig_confidence_interval}
\end{figure}

Recall that Theorem 2 states that the estimate produced by the CHS algorithm is asymptotically normally distributed when there are no Byzantine devices. In this section, we aim to inspect this inference property of the CHS algorithm on logistic regression. Fixing the dimension $p=d=20$, we generate the true parameter and data points as in Example 1. The 95$\%$ confidence interval of the first component of the true parameter is constructed through
\begin{align*}
\left(\widehat{\theta}_1-\frac{1.96}{\sqrt{N}}\{\widehat{\bSigma}(\widehat{\btheta})\}^{\frac{1}{2}}_{11},~ \widehat{\theta}_1+\frac{1.96}{\sqrt{N}}\{\widehat{\bSigma}(\widehat{\btheta})\}^{\frac{1}{2}}_{11}\right),
\end{align*}
where $\widehat{\theta}_1$ is the first component of the estimated parameter $\widehat{\btheta}$ and $\{\widehat{\bSigma}(\widehat{\btheta})\}_{11}$ is the first diagonal element of the estimated asymptotic covariance which also depends on the estimated parameter $\widehat{\btheta}$. Here we use a plug-in estimator for the covariance matrix
\begin{align*}
\widehat{\bSigma}(\btheta)= \bH^{-1}(\btheta)\left(\frac{1}{nK}\sum_{k=1}^K\sum_{i=1}^n (\nabla\ell(\bx_{ki},\btheta)-\bg_k(\btheta))(\nabla\ell(\bx_{ki},\btheta)-\bg_k(\btheta))^\top\right)\bH^{-1}(\btheta),
\end{align*}
where $\bg_k(\btheta)=n^{-1}\sum_{i=1}^n\nabla\ell(\bx_{ki},\btheta)$, $\bH(\btheta)=(nK)^{-1}\sum_{k=1}^K\sum_{i=1}^n\nabla^2\ell(\bx_{ki}, \btheta)$.
The coordinate-wise median aggregated estimate which is the initial estimate of the CHS algorithm is also included to display the improvement obtained from iteration.
We compare coverage rate and length of confidence intervals under two scenes: fixed total sample size $N$ and fixed local sample size $n$.
In the fixed $N$ case, the total sample size $N=50000$ is fixed while in the fixed $n$ case, the local sample size $n=500$ is fixed. Hyperparameter settings for $R,T,\Gamma,\gamma$ are the same as in Example 1.
Results are shown in Figure \ref{fig_confidence_interval}.

In the fixed $N$ case, the CHS confidence interval has a coverage rate that is slightly lower than GLB's, which fluctuates around the nominal coverage rate: $95\%$. The confidence interval length of CHS is also close to GLB's even when $K=100$. This shows the strong scalability of CHS, which means
its inference property can be used without requiring too large a sample size on local workers.
In contrast, median-based confidence intervals drop to a zero coverage rate when $K\geq40$ and exhibit a smooth increase in length as $K$ grows larger.
For the fixed $n$ case, we see that GLB and CHS also have close coverage rates and confidence interval lengths.
In the fixed $n$ case, when $K$ grows larger, it means an increase in the total sample size $N$. As $N$ increases, the confidence interval lengths
of CHS and GLB both show a decrease which reflects a reduced variance brought by a larger total sample size $N$. Although MED also has a decreased confidence interval length as $K$ increases, its standard deviation is larger. Furthermore, its coverage rate remains zero and has no improvement as the total sample size increases, which confirms the effect of bias on the plain median aggregated parameter.
In general, the gap between asymptotic confidence intervals based on MED and CHS displays the gain of CHS iteration. The very close performance of CHS and GLB reveals CHS approaching its best possible target: GLB on various $n,K$. However, note that both the empirical Hessian $\bH(\btheta)$ and the covariance of the gradient are of order $O(d^2)$ so inference incurs higher communication costs than estimation.

\FloatBarrier

\section{Real Data Example}

In this section, we apply the CHS and MCHS algorithms to public building energy load data (\url{https://www.kaggle.com/c/ashrae-energy-prediction}).
The overall goal is to accurately predict the energy load using weather information and building characteristics.
Each building can be viewed as a worker of the whole energy system and there is certainly some degree of heterogeneity in the energy consumption patterns on different buildings.
We include 133 office buildings in the dataset and do not sample candidates.
We take GPR (Gaussian Process Regression) \citep{wang2023intuitive} as our modelling tool.
Here we use the RBF (Radial Basis Function) kernel. Recall that for any two feature vectors $\bx_1$ and $\bx_2$, the RBF kernel gives
\begin{equation*}
k(\bx_1,\bx_2)=j^2\exp\left\{-\frac{1}{2l^2}(\bx_1-\bx_2)^\top(\bx_1-\bx_2)\right\},
\end{equation*}
where the three parameters are collected in $\btheta=(j,l,\sigma_n)^\top$.
The local Hessian has been truncated to promise its positive definiteness.

\begin{figure}[!htbp]
  \centering
  \includegraphics[width=\linewidth]{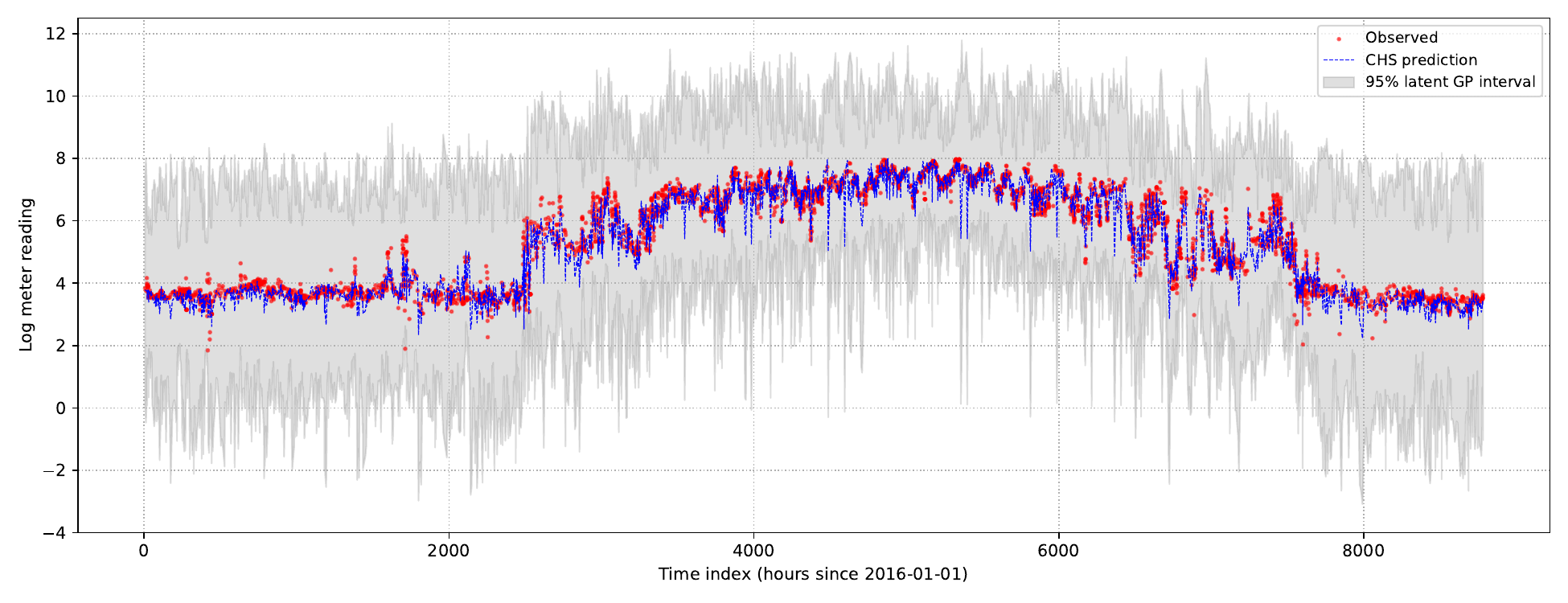}
  \caption{The prediction result of building 0 using the CHS parameter in group 1 of Table~\ref{tab:real-data}. Building 0 in group 1 is set to be a Byzantine building. Hence its data have not actually been utilized during the training process of group 1, and it is therefore suitable for use as a testing building. The shaded area is the point-wise $95\%$ confidence interval.}
  \label{fig:real_data}
\end{figure}

In this section, we implement three algorithms: CHS, MCHS, and GLB(SGD) (global using stochastic gradient descent) aiming to validate the accuracy and robustness of CHS and MCHS.
We take $133$ office buildings as training data. Their chilled water consumption is the regression response, and building characteristics and weather information are regressors.
The training process has been divided into 7 groups.
In each group we select 19 buildings as Byzantine buildings so that during the training process, any message transmitted to the master by these buildings will be replaced by a quantity of equal dimension with all entries filled with zeros.
Results are shown in Table \ref{tab:real-data} and Figure \ref{fig:real_data}.
\begin{table}[!htbp]
  \setstretch{1.12}\normalsize\setlength{\tabcolsep}{4pt}
  \centering
  \caption{Training result for the real data example. The initial value is the coordinate-wise median of all buildings' local estimates. $\alpha_{\rm obs}$ indicates the sample size proportion of Byzantine buildings in this group. Group 8 ($\alpha_{\rm obs}=0$) indicates no Byzantine building.}
  \label{tab:real-data}
  \begin{tabular}{cccccccccc}\toprule
            &             & \multicolumn{3}{c}{parameter}  & loss($10^6$) & \multicolumn{3}{c}{Initial (median)} & loss($10^6$) \\ \cline{3-5}\cline{7-9}
                          &             & $j$ & $l$ & $\sigma$           &    & $j$ & $l$ & $\sigma$  &               \\
                          & CHS         & 4.88 & 0.98  & 3.26  & 1.29 & & & & \\
  Group 1                 & MCHS        & 3.30 & 0.60  & 1.73  & 1.44 &                   2.81 & 0.89 & 1.44 & 1.75 \\
  ($\alpha_{\rm obs}=0.15$)
                          & GLB(SGD)    & 5.33 & 2.00  & 3.82  & 1.30  &&&& \\ \hline
                          & CHS         & 5.03 & 0.97  & 3.33  & 1.30 & & & & \\
  Group 2                 & MCHS        & 3.13 & 0.67  & 2.16  & 1.39 &                   2.81 & 0.82 & 1.50 & 1.71 \\
  ($\alpha_{\rm obs}=0.15$)
                          & GLB(SGD)    & 5.36 & -1.98 & 4.21  & 1.32 &&&& \\ \hline
                          & CHS         & 5.13 & 1.05  & 3.17  & 1.25  & & & & \\
  Group 3                 & MCHS        & 3.19 & 0.67  & 2.00  & 1.35&                    2.99 & 1.00 & 1.27 & 1.87 \\
  ($\alpha_{\rm obs}=0.16$)
                          & GLB(SGD)    & 5.89 & -2.04 & 4.18  & 1.27 &&&& \\ \hline
                          & CHS         & 4.96 & 1.17  & 3.25  & 1.23 & & & & \\
  Group 4                 & MCHS        & 2.91 & 0.66  & 1.63  & 1.45&                    2.65 & 1.00 & 1.34 & 1.80 \\
  ($\alpha_{\rm obs}=0.18$)
                          & GLB(SGD)    & 5.81 & -2.33 & 3.55  & 1.25 &&&& \\ \hline
                          & CHS         & 5.08 & 1.06  & 3.28  & 1.47 & & & & \\
  Group 5                 & MCHS        & 3.63 & 0.74  & 2.04  & 1.57 &                   2.62 & 0.81 & 1.72 & 1.77 \\
  ($\alpha_{\rm obs}=0.03$)
                          & GLB(SGD)    & 5.59 & 2.25  & 3.67  & 1.49 &&&& \\ \hline
                          & CHS         & 5.24 & 1.11  & 3.45  & 1.25 & & & & \\
  Group 6                 & MCHS        & 3.20 & 0.64  & 1.69  & 1.45 &                   2.99 & 1.00 & 1.44 & 1.77 \\
  ($\alpha_{\rm obs}=0.19$)
                          & GLB(SGD)    & 5.73 & -2.10 & 3.62  & 1.26 &&&& \\ \hline
                          & CHS         & 5.22 & 1.05  & 3.31  & 1.31 & & & & \\
  Group 7                 & MCHS        & 3.05 & 0.61  & 1.50  & 1.58 &                   2.78 & 0.89 & 1.27 & 1.97 \\
  ($\alpha_{\rm obs}=0.14$)
                          & GLB(SGD)    & 5.69 & -1.84 & 4.34  & 1.33 &&&& \\ \hline
                          & CHS         & 5.14 & 1.06 & 3.29   & 1.52 & & & & \\
  Group 8                 & MCHS        & 3.42 & 0.78 & 2.19   & 1.61 &                   3.40 & 1.00 & 1.77 & 1.80 \\
  ($\alpha_{\rm obs}=0$)
                          & GLB(SGD)    & 5.92 & -2.12 & 3.87  & 1.53 &&&& \\ \bottomrule
  \end{tabular}
\end{table}

From Table \ref{tab:real-data}, we see that the loss function value of the initial estimate, the coordinate-wise median, still has some overt distance to the final loss function value output by the three algorithms.
In Table \ref{tab:real-data}, there are some negative values in the final parameter output.
This is due to the loss function parametrization.
We attempt to find the optimal $j,l,\sigma$ which are shown in the objective with $j^2,l^2,\sigma^2$, which implies that the objective is symmetric.
The loss function value output by CHS is even slightly better than that output by GLB(SGD) in most cases while MCHS has some obvious loss of accuracy compared with CHS and GLB(SGD).

\section{Conclusion}
In this work, we proposed two federated learning algorithms: CHS and MCHS.
The CHS algorithm is a basic version.
The usage of the convex hull search technique makes it possible to efficiently solve the quadratic surrogate loss and enable an aggressive step size.
The established theoretical result shows that the CHS algorithm enjoys high-probability linear convergence and can be utilized for statistical inference when there is no corruption.
However, the established theoretical guarantee for CHS has a limit: the contamination should be bounded.
Based on the CHS algorithm, we further propose a more robust version: the MCHS algorithm.
For MCHS, we establish the error bound without directly restricting the magnitudes of corrupted reports in these two aggregation channels. The resulting guarantee depends on the dispersion of honest workers' reports and the proportion of Byzantine workers.
Its strengthened robustness is empirically validated: MCHS performs better than CHS in more complex contamination and at a higher contamination proportion $\alpha$.
We test broadly on smooth and convex, non-smooth and convex, and smooth and non-convex losses. The proposed CHS and MCHS algorithms show remarkable performance and wide applicability.
They are promising in the application of large-scale federated learning systems.

\clearpage

\phantomsection\pdfbookmark[1]{References}{main-bibliography}

\end{document}